\documentclass[11pt]{article}

\usepackage[preprint]{acl}

\usepackage{times}
\usepackage{latexsym}
\usepackage[T2A,T1]{fontenc}
\usepackage[utf8]{inputenc}
\usepackage{microtype}
\usepackage{inconsolata}
\usepackage{graphicx}
\usepackage{booktabs}
\usepackage{subcaption}
\usepackage{amsmath}
\usepackage{amssymb}
\usepackage{xcolor}
\usepackage{enumitem}
\usepackage{placeins}
\usepackage{fancyvrb}
\usepackage{multicol}

\newcommand{\R}{\mathbb{R}}
\newcommand{\T}{^{\top}}
\newcommand{\norm}[1]{\lVert #1\rVert}

\title{Beyond the Residual Stream:\\Concept Steering through Recurrent States}
\newcommand{\affmark}[1]{\textsuperscript{#1}}
\author{%
  \textbf{Stepan Epifantsev\affmark{1,2,*,\textdagger}},\quad
  \textbf{Viacheslav Chaunin\affmark{1,*}},\quad
  \textbf{Vladimir Luzin\affmark{3,*}},\quad
  \textbf{Petr Tsyganov\affmark{4,2,*}},\\
  \textbf{Elena Tutubalina\affmark{1,5}},\quad
  \textbf{Oleg Rogov\affmark{1,6}},\quad
  \textbf{Kirill Afendulev\affmark{1,2}}\\[4pt]
  \affmark{1}AIRI, Russia\\
  \affmark{2}YSDA, Russia\\
  \affmark{3}AI Talent Hub, ITMO University, Russia\\
  \affmark{4}ITMO University, Russia\\
  \affmark{5}HSE University, Russia\\
  \affmark{6}MTUCI, Russia\\[3pt]
  \normalsize\affmark{*}Equal contribution.\qquad
  \affmark{\textdagger}\texttt{sepifantsev@ysda.education}%
}
\hypersetup{
  pdftitle={Beyond the Residual Stream: Concept Steering through Recurrent States},
  pdfauthor={Stepan Epifantsev, Viacheslav Chaunin, Vladimir Luzin, Petr Tsyganov, Elena Tutubalina, Oleg Rogov, Kirill Afendulev},
  pdflang={en}
}

\begin{document}
\maketitle

\begin{abstract}
Activation steering typically adds a vector to the residual stream.
Hybrid language models carry a matrix-valued recurrent state, which persists across tokens and is read out by
the current query. We study this state as a steering site, an approach we
call Hybrid Steering (HyS), and compare it with Contrastive Activation Addition
(CAA) in the residual stream. Steering matrices,
obtained as mean state differences between contrasting texts, are low-rank. A
single additive write fades as the model reads further context, so we
introduce a clamp: a delta-rule write that holds the state's projection on the
leading key directions fixed at every token. HyS combines up to five concepts without subset-specific retuning and better preserves their individual effects than CAA. It is more selective than CAA as well: when the
answer language is changed, it rewrites the prose but leaves generated code
intact. Recurrent states are therefore a natural site for controlling hybrid
models, with more adaptive and composable behaviour than residual steering.
\end{abstract}

\section{Introduction}
\label{sec:intro}

\begin{figure}[t]
  \centering
  \includegraphics[width=\columnwidth]{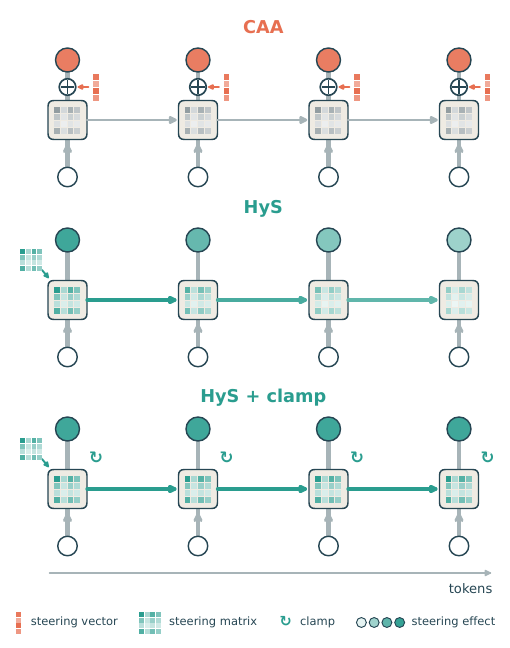}
  \caption{CAA adds a steering vector to the residual stream at every token.
 HyS writes a steering matrix once into the recurrent state
  of a GDN layer, which carries it to later tokens with slow forgetting; the
  clamp restores it after every token. Output colour shows the steering effect on each token.}
  \label{fig:teaser}
\end{figure}

Activation steering controls a language model at inference time by adding a
concept direction to its hidden activations
\citep{turner2023activation,zou2023representation}. In Contrastive Activation
Addition (CAA), the direction is the mean difference between residual-stream
activations on positive and negative examples, which is added at every generated
position \citep{rimsky-etal-2024-steering}. This uniform application is a
common source of side effects. Stronger steering buys more control at the price
of fluency and task accuracy, lacking the selectivity over the generated texts \citep{stickland2024steering,tan2024analysing}.

Transformer layers, however, are no longer the only building blocks of large
language models. State-space models and linear-attention recurrences utilize a fixed-size matrix state and process each new token in
constant time \citep{katharopoulos2020transformers,gu2023mamba}. The delta rule
turns this state into an associative memory that overwrites the value stored
under a key \citep{schlag2021linear,yang2024parallelizing}, and Gated DeltaNet
adds data-dependent forgetting \citep{yang2025gated}. Recent production models
are hybrids that interleave such layers with softmax attention: Qwen3-Next and
Qwen3.5 use Gated DeltaNet \citep{qwen2025qwen3next,qwen2026qwen35}, Falcon-H1
uses Mamba-2 \citep{dao2024transformers,zuo2025falcon}, and Jamba and Griffin
mix attention with other recurrences \citep{lieber2024jamba,de2024griffin}.

These recurrent layers offer a place to steer. Their state differs from
a residual vector in three main ways. It is a matrix per head, so a contrastive
direction becomes a steering matrix. It persists from token to
token on its own and is rewritten by the layer's update rule. And it acts on the
output only through the current query, so the same edit can matter for some
tokens and not for others. We call this approach Hybrid Steering
(HyS); Figure~\ref{fig:teaser} contrasts it with residual steering.

We therefore investigate how steering through the recurrent state compares
with residual steering. We ask how effective it is, what it costs in
capability, how long it lasts, how well
it composes several concepts, and how selective it is. We work with Qwen3.5-9B and
Falcon-H1-7B-Instruct.

In this paper we show that:
\begin{itemize}[leftmargin=*,itemsep=1pt,topsep=2pt]
  \item HyS steers both Qwen3.5-9B and Falcon-H1 and preserves capabilities
  no worse than CAA at matched concept expression (\S\ref{sec:res-works}).
  \item Steering matrices are low-rank: a few singular components carry the
  concept, and the apparent rank shrinks as more contrastive text pairs are averaged
  (\S\ref{sec:res-rank}).
  \item On Qwen the GDN update erases a single write, which is why we
  introduce the clamp, a natural derivative of the delta rule: after every
  native update it repeats the write along the steering key, so its effect
  does not decay with context. Falcon-H1 does not erase the write, and
  low-rank and full-rank steering persist there without the clamp
  (\S\ref{sec:res-decay}).
 \item On Qwen3.5-9B, HyS with clamp and root-sum-of-squares (RSS) rescaling combines up to five concepts with fixed individual settings. For all five features, the loss of expression from single-concept steering to the five-concept combination is smaller than under CAA 
 (\S\ref{sec:res-compose}).
  \item HyS acts only where it is needed: when the answer language of a code
  task is steered to Russian, it translates the explanation, but keeps the code
  in English, whereas CAA also renames identifiers into Russian
  (\S\ref{sec:res-selective}).
\end{itemize}

\section{Background and Related Work}
\label{sec:related}

\subsection{Recurrent states in hybrid models}
\label{sec:recurrent}

Attention layer keeps the keys and values of all previous tokens and compares
every new query with them, so its memory and compute grow with the context size.
Recurrent layers instead compress the prefix into a fixed-size matrix per head,
the recurrent state: an association between a key-like and a value-like vector
is written into it, and the current token reads it with a query-like vector.
This keeps the cost per token constant, which allows hybrid models to process long contexts cheaply.
Mamba-2 and Gated DeltaNet follow this scheme.

\paragraph{Mamba-2.}
Mamba-2 \citep{dao2024transformers} is a selective state-space model
\citep{gu2023mamba}. For one head, the state $M_t\in\R^{d_h\times d_s}$ stores
the history of the head inputs $x_t\in\R^{d_h}$, indexed by input vectors
$b_t\in\R^{d_s}$ that play the role of keys. With a step size $\Delta_t>0$ and
a learned decay $a<0$,
\begin{equation}
 M_t=e^{\Delta_ta}M_{t-1}+\Delta_t\,x_tb_t\T,\qquad
 y_t=M_tc_t
 \label{eq:mamba}
\end{equation}
The factor $e^{\Delta_ta}\in(0,1)$ partially erases the state, the outer product
writes the current input, and the head output $y_t$ is calculated with the
vector $c_t$. The update only adds: it never removes content stored along a
particular direction.

\paragraph{Gated DeltaNet.}
Gated DeltaNet \citep{yang2025gated} extends linear attention, a fast-weight
memory written with key--value outer products
\citep{katharopoulos2020transformers,schlag2021linear}, with the delta rule:
before storing $v_t$ under key $k_t$, the layer removes the value currently
stored there \citep{schlag2021linear,yang2024parallelizing}. With a decay
$\alpha_t\in(0,1)$, a write strength $\beta_t\in(0,1)$, unit-norm
$q_t,k_t\in\R^{d_k}$ and values $v_t\in\R^{d_v}$, the state
$S_t\in\R^{d_k\times d_v}$ is updated and read as
\begin{align}
 S_t &= \alpha_t\bigl(I-\beta_tk_tk_t\T\bigr)S_{t-1}+\beta_t\,k_tv_t\T
       \label{eq:recurrence}\\
 o_t &= \frac{S_t\T q_t}{\sqrt{d_k}}
       \label{eq:readout}
\end{align}
Qwen3.5 alternates three GDN layers with one softmax-attention layer;
Appendix~\ref{app:arch} gives the full layer and the Falcon-H1 dimensions.

\subsection{Activation steering}
\label{sec:rel-steering}

Activation steering is a technique based on the linear representation hypothesis, which changes model behaviour at inference time without
changing its weight
\citep{park2024linear}. Activation Addition \citep{turner2023activation}, CAA
\citep{rimsky-etal-2024-steering} and representation engineering
\citep{zou2023representation} add a concept direction to the residual stream at every
position. Their effect varies between inputs \citep{tan2024analysing}, strong
steering degrades unrelated abilities unless it is trained against side effects
\citep{stickland2024steering} or gated \citep{lee2024programming}. Also, combining several directions is hard as they interfere together \citep{vanderweij2024extending,scalena2024multi}.

\subsection{Interpretability and steering of recurrent states}
\label{sec:rel-recurrent}

Contrastive steering and other interpretability tools developed for
transformer architecture transfer to hybrid model when applied to the residual stream
\citep{paulo2024transformer}. Work on the recurrent state itself is more
recent. \citet{lee2026linear} trace with causal interventions how gated linear
attention and Gated DeltaNet models write, keep and read facts in their state.
\citet{wang2026residual} show that Mamba states support verbal readout and
steer through them. \citet{afendulev2026attention} separate the two channels of
hybrid models: attention retrieves exact content,
while the recurrent state controls the output language and persona. A related line tunes the state instead of steering it,
learning an initial state or a state offset for adaptation
\citep{galim2024peft,kang2025state}. We use the recurrent state of a hybrid model as a steering site, exploiting the delta-rule update.

\section{Method}
\label{sec:method}

\subsection{Steering matrices}
\label{sec:directions}

A concept is defined by positive examples, which express it (for example
answers in Russian or with theistic framing), and negative examples, which
express its opposite (answers in English or with atheistic framing). We collect
$N$ positive texts $x_i^+$ and $N$ negative texts $x_i^-$
(\S\ref{sec:setup}), and run the model on each text separately, starting from
an empty recurrent state $S_0=0$. For layer $\ell$ and head $h$ we record the
GDN state after the last token of the text, $S^+_{\ell
h,i}$ for positive and $S^-_{\ell h,i}$ for negative texts. The steering matrix
of the head is the difference of the mean states
\begin{equation}
 D_{\ell h}=\frac1N\sum_{i=1}^{N}S^+_{\ell h,i}
           -\frac1N\sum_{i=1}^{N}S^-_{\ell h,i}
 \label{eq:direction}
\end{equation}
Adding a positive multiple of $D_{\ell h}$ to the state of head $h$ in layer
$\ell$ moves it toward the mean state of the positive examples. Below we drop
the indices $\ell h$ for brevity.

\paragraph{Singular structure.}
We write the singular value decomposition of a steering matrix as
\begin{equation}
 D=\sum_{j=1}^{d_k}\sigma_j\,u_jw_j\T=U\Sigma W\T
 \label{eq:svd}
\end{equation}
with $\sigma_1\ge\sigma_2\ge\dots\ge0$. The two families of singular vectors
have different roles. In a GDN head the left singular vectors $u_j$ live in
key space: the current query reads component $j$ through $u_j\T q_t$, so they
select the tokens on which the edit acts. The right singular vectors $w_j$ live
in value space and determine what the edit writes. In a Mamba-2 head the two
roles are swapped (Appendix~\ref{app:readout}). For rank-1 steering we
use the leading component $D^{(1)}=\sigma uw\T$ with $u=u_1$, $w=w_1$ and
$\sigma=\sigma_1$, the closest rank-one matrix to $D$ in Frobenius norm;
truncations to a general rank $r$ are given in Appendix~\ref{app:rankr}. In experiments we
describe the spectrum by the stable rank and $r_{90}$
(Appendix~\ref{app:rank-method}).

\subsection{Hybrid Steering}
\label{sec:additive}

HyS writes the steering matrix into every GDN head once. For the rank-one
matrix the write is
\begin{equation}
 S\leftarrow S+c\,\sigma uw\T
 \label{eq:additive}
\end{equation}
where $c>0$ is the steering coefficient, shared by all heads; the full-rank
write $S\leftarrow S+cD$ is used for comparison. We denote by
\begin{equation}
 \Delta S_t=S'_t-S_t
 \label{eq:effect}
\end{equation}
the steering effect at token $t$: the difference between the state of the
steered run, $S'_t$, and that of the unsteered run. At the token of the
write $\Delta S_0=c\sigma uw\T$; afterwards $\Delta S_t$ evolves under the GDN
update and contracts geometrically: on a fixed token sequence,
$\norm{\Delta S_t}$ shrinks at least by the forget gate $\alpha_t<1$ at every
step (Appendix~\ref{app:decay}).

In our experiments HyS is applied at the last token of the prompt. In the persistence experiments (\S\ref{sec:res-decay}), intervention starts at the first token after the question, before the filler text; Appendix~\ref{app:token-position} shows why the write is placed there.

\subsection{Clamp}
\label{sec:clamp}

On Qwen3.5-9B the GDN update erases a single write as context accumulates: a
rank-one write within a few tokens, the full matrix within several hundred
(\S\ref{sec:res-decay}). The clamp keeps the steering
effect from decaying. On each token, after the native GDN update, it adds one extra step that replaces the state's projection on
the steering key $u$ by a fixed target:
\begin{equation}
S \leftarrow \bigl(I-uu\T\bigr)S+c\,\sigma uw\T
 \label{eq:clamp}
\end{equation}
After this step $u\T S=c\sigma w\T$, while every component of the state
orthogonal to $u$ is left unchanged.

This is the delta-rule write of Eq.~\ref{eq:recurrence} with key $u$, value
$c\sigma w$, write strength one and no decay. The clamp stores $c\sigma w$
under the steering key and overwrites whatever the native update has written
along it.

\paragraph{Multi-concept rescaling.}
For the composition experiments we combine separately calibrated rank-one
steering matrices. Concept $m$ has its own coefficient $c_m$, and a common
multiplier $\lambda$ scales all coefficients together to set the overall
strength. At layer $\ell$ let $A_{\ell,m}=\lambda c_m D^{(1)}_{\ell,m}$, where
$D^{(1)}_{\ell,m}$ stacks the rank-one steering matrices of all heads of that
layer, so that norms are taken over the whole layer. Offsets of several
concepts can cancel or amplify each other when summed, so we rescale their sum
to the root-sum-of-squares (RSS) of the individual norms,
\begin{equation}
 \gamma_\ell=\sqrt{\textstyle\sum_m\norm{A_{\ell,m}}_F^2}\big/
 \norm{\textstyle\sum_m A_{\ell,m}}_F
 \label{eq:composition-rss}
\end{equation}
and multiply all offsets at layer $\ell$ by $\gamma_\ell$, which preserves
their relative amplitudes; for a single concept $\gamma_\ell=1$. Clamp
correction rates are unchanged; implementation details are given in
Appendix~\ref{app:compose}.

\begin{table}[t]
  \centering
  \small
  \setlength{\tabcolsep}{4pt}
  \begin{tabular}{@{}ll@{}}
    \toprule
    Concept (negative $\to$ positive) & Examples \\
    \midrule
    en $\to$ ru, fr, ar, hi & OPUS-100 \\
    plain $\to$ technical & PLABA \\
    atheistic $\to$ theistic & Qwen-written \\
    binary $\to$ probabilistic & Qwen-written \\
    factual $\to$ fictional & Qwen-written \\
    isolated $\to$ comparative & Qwen-written \\
    prose $\to$ numbered list & Text transformation \\
    neutral $\to$ fairy tale & Qwen-written \\
    924 story contrasts & Feature Stories \\
    \bottomrule
  \end{tabular}
  \caption{Concepts and the source of their positive and negative examples.
  Composition-specific sources and pair counts
  are given in Appendix~\ref{app:compose}.}
  \label{tab:concepts}
\end{table}

\subsection{Residual baseline}
\label{sec:caa}

As the residual-stream baseline we use CAA at one decoder layer
\citep{rimsky-etal-2024-steering}: the mean difference $s$ of last-token
residual activations between the same positive and negative texts is added at
every position,
\begin{equation}
 h\leftarrow h+a\,s
 \label{eq:caa}
\end{equation}
with the CAA coefficient $a$. The layer and the coefficient grid of each
experiment are given in the corresponding appendix.

\subsection{Models, concepts and evaluation}
\label{sec:setup}

\paragraph{Models.}
We use Qwen3.5-9B and Falcon-H1-7B-Instruct (Appendix~\ref{app:arch}).
Generation is greedy, uses the chat template, and has thinking disabled; token
limits are given with each protocol.

\paragraph{Concepts.}
Table~\ref{tab:concepts} lists the concepts and the sources of their examples.
Language steering matrices use parallel English--target sentences from
OPUS-100 \citep{zhang2020opus100}; in the composition experiments French uses
128 English--French pairs from FLORES-200. Plain versus technical language uses
PLABA \citep{attal2023plaba}. The framing concepts use 750 short answers per
side, written by Qwen3.5-9B under an instruction to express the concept or its
opposite. In the composition experiments, numbered structure and probabilistic
framing each use 256 matched prompt pairs with contrasting instructions.
Source passages for numbered structure come from the synthetic
text-transformation dataset.%
\footnote{\href{https://huggingface.co/datasets/sugiv/synthetic-text-transformation-dataset}{\texttt{sugiv/synthetic-text-transformation-dataset}}}
For both concepts, GDN directions are extracted from recurrent states
at the assistant-prefix boundary, before answer generation. The rank distribution experiment uses 100-pair story contrasts
from the Feature Stories dataset.%
\footnote{\href{https://huggingface.co/datasets/AntonKorznikov/feature_stories}{\texttt{AntonKorznikov/feature\_stories}}}
Languages are detected with Lingua; other concepts are scored by LLM judges
(Appendix~\ref{app:judge}).

\begin{figure}[t]
    \centering
    \includegraphics[width=\columnwidth]{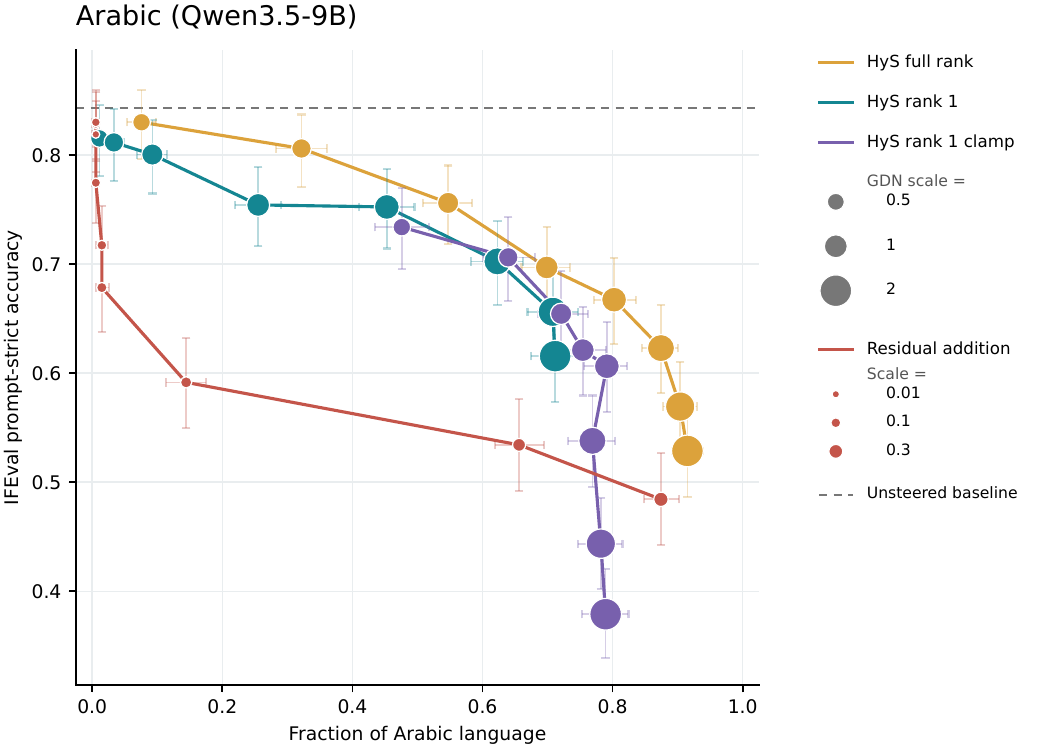}
    \captionsetup{justification=raggedright,singlelinecheck=false}
    \caption{Arabic steering in Qwen3.5-9B. Fraction of Arabic and IFEval prompt-strict accuracy. Curves compare full-rank HyS, rank-one HyS,
    rank-one clamp, and CAA. Horizontal bars
    show pointwise 95\% bootstrap intervals for language confidence;
    vertical bars show 95\% Wilson intervals for IFEval accuracy.
    Lines connect increasing intervention scales; marker sizes encode
    scale within each method. The dashed line shows an
    unsteered reference.}
    \label{fig:works}
\end{figure}

\begin{figure*}[t]
  \centering
  \includegraphics[width=\textwidth]{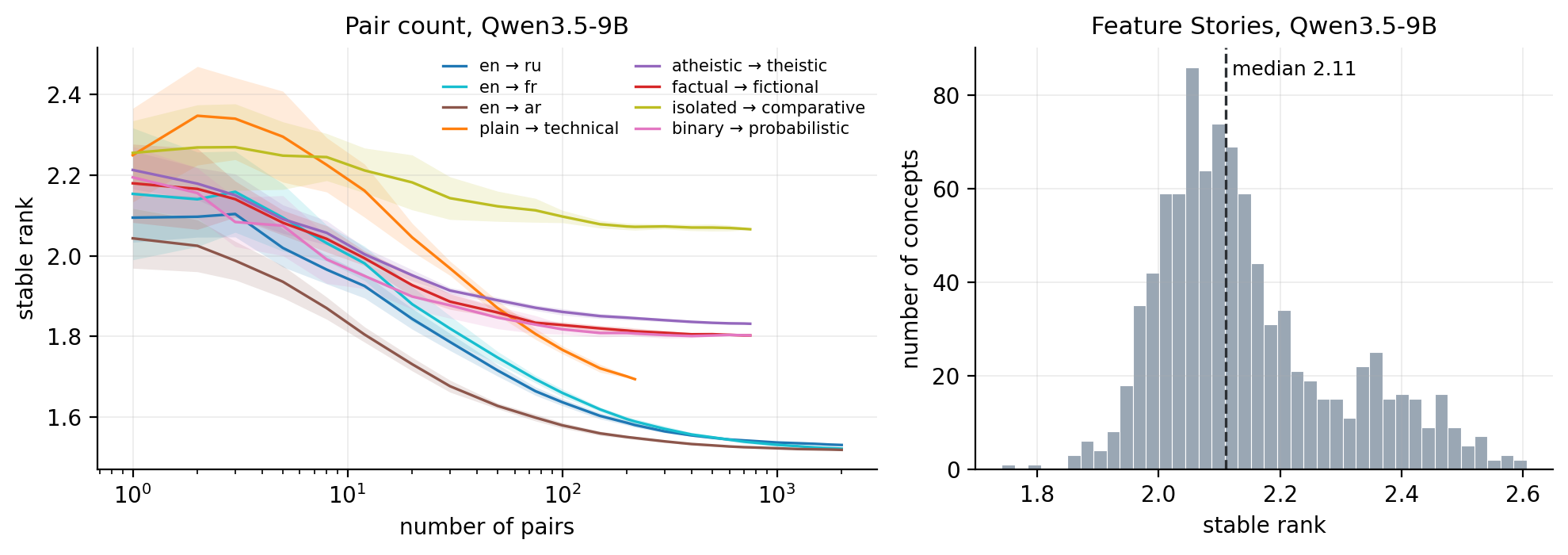}
  \caption{Stable rank of HyS steering matrices in Qwen3.5-9B, per head and
  averaged over 24 layers $\times$ 32 heads. Left: as a function of the number
  of averaged example pairs for eight concepts (sources in
  Table~\ref{tab:concepts}); shading is bootstrap 95\% confidence interval. Right: distribution over 924 Feature Stories concepts at 100
  pairs each; the dashed line marks the median.}
  \label{fig:rank}
\end{figure*}

\paragraph{Capabilities.}
IFEval measures instruction following by prompt-level strict
accuracy on 541 prompts \citep{zhou2023ifeval}. Accuracy intervals
are pointwise 95\% Wilson intervals. Language-expression intervals
for the archived Falcon comparisons use 2,000 bootstrap resamples;
the Qwen within-IFEval confidence plots use 1,000 resamples.

\section{Results}
\label{sec:results}

\subsection{Steering through the recurrent state works}
\label{sec:res-works}

Figure~\ref{fig:works} compares rank-one, rank-one clamp and full-rank HyS
with CAA for Arabic steering in Qwen3.5-9B. Arabic expression is measured on a random subset of 50 AlpacaEval
questions \citep{li2023alpacaeval}. At matched Arabic
expression, every HyS variant keeps higher accuracy than residual steering.
The rank-one clamp matches the single rank-one write where the two overlap and
extends the tradeoff further: the single write saturates near 0.71, while the
clamp reaches about 0.8. Full-rank addition gives the strongest Arabic
expression, but its accuracy falls quickly as its strength grows. At a mean
confidence of 0.874 it retains 62.3\% accuracy, against 48.4\% for CAA. The Falcon Arabic comparison and the French and Russian
Qwen tradeoffs appear in Appendix~\ref{app:ifeval-pairs}.

\subsection{Steering matrices are low-rank}
\label{sec:res-rank}

For eight concepts we compute steering matrices from growing numbers of example
pairs and record their rank and their cosine to the matrix from the full pool
(Appendix~\ref{app:rank-method}).

Figure~\ref{fig:rank} (left) shows that steering matrices are low-rank and that as more pairs are averaged, the
stable rank falls to about 1.5 for the languages and to 1.7--2.1 for the other
concepts. The orientation of the matrix settles faster than its rank: its
cosine to the full-pool matrix exceeds 0.99 after a few hundred pairs
(Fig.~\ref{fig:rank-qwen}, left). Low rank holds across wide range of concepts: over 924 Feature
Stories concepts at 100 pairs each, the median stable rank is 2.1 (Fig.~\ref{fig:rank}, right). $r_{90}$ and Falcon-H1 results show the
same trends (Appendix~\ref{app:rank-results}).

\subsection{Decay of Hybrid Steering}
\label{sec:res-decay}
\begin{figure}[t]
  \centering
  \makebox[\columnwidth][c]{\includegraphics[width=1.05\columnwidth]{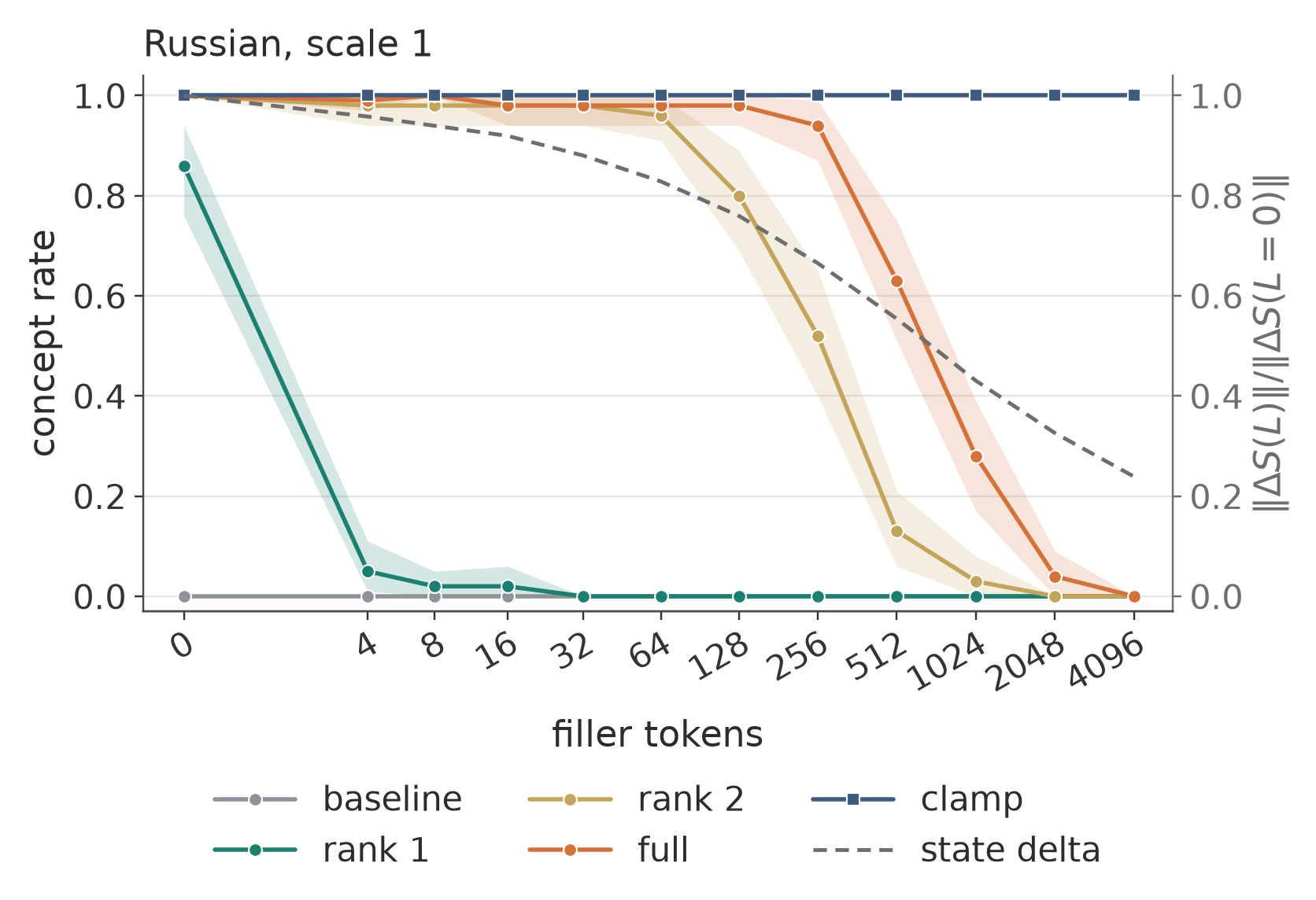}}
  \caption{Russian answers in Qwen3.5-9B at scale $1$, after $L$ filler
  tokens between the question and the answer. A single write fades, earlier
  for rank $1$ than for rank $2$ or the full matrix. The rank-one clamp,
  applied at every token, stays at $1$. CAA is omitted because it does the
  same: it is $1$ at every length. The dashed line is
  $\norm{\Delta S(L)}/\norm{\Delta S(L=0)}$. Shading is a $95\%$ bootstrap
  over questions.}
  \label{fig:decay}
\end{figure}

We apply one HyS write after the question and let the model read $L$ tokens of
unrelated filler before it answers
(Appendix~\ref{app:persist-method}). On Qwen3.5-9B the write is erased, and higher rank lasts longer
(Fig.~\ref{fig:decay}). For Russian, rank one is gone after four filler
tokens, rank two after a few hundred, and the full matrix after about a
thousand. French, Arabic and Hindi fade in the same order (Fig.~\ref{fig:qwen-languages}).

The dashed curve is the norm of the steering effect $\Delta S$. It shrinks
smoothly, as the GDN update predicts (Appendix~\ref{app:decay}), justifying the steering effect decrease. The
rank-one clamp keeps the answer in Russian over the whole range, as CAA does.

Falcon-H1-7B-Instruct does not forget the write by its design. Every rank keeps all four languages high up to $4096$ filler tokens
(Fig.~\ref{fig:falcon-languages}), so Falcon needs no clamp. The other
concepts are in Appendix~\ref{app:persist-results}.

The steering effect persists from the GDN states and Attention mechanism. Attention matters mainly for where the write is placed
(Appendix~\ref{app:token-position}). A write placed once the question has been
read survives the filler, even with the
attention projections replaced by those of the unsteered run. An earlier write, at the start of the question or inside a filler
before it, reaches the answer only partly, and mainly through the attention
value-vectors, which decide what attention copies, rather than the query- and key-vectors,
which decide where it looks.

\subsection{Composing multiple concepts}
\label{sec:res-compose}

We test whether separately calibrated HyS interventions retain their effects
when combined. We use five concepts spanning distinct, potentially compatible
aspects of an answer: numbered structure (N), French language (F), technical
language (T), theistic framing (R), and probabilistic framing (P). These
properties can coexist, allowing us to test simultaneous control without
requiring mutually exclusive behaviors.

Each concept is calibrated on separate development prompts, and its
setting is reused unchanged in every combination. We evaluate all
31 non-empty subsets on 32 held-out questions, comparing rank-one
HyS with clamp and RSS rescaling against additive residual steering
(CAA). The main comparison uses identical questions and system
instructions, a 4,096-token generation limit, and the same frozen
Judge configuration and feature rubrics. A common multiplier
$\lambda$ scales the overall strength; configurations and strength
sweeps are given in Appendix~\ref{app:compose}.

Figure~\ref{fig:compose} shows each feature's mean expression as the number of
active concepts increases. Each point averages all concept combinations of that
size containing the feature, with the single-concept condition supplying its
reference level. For every evaluated feature, the decrease in mean expression from single-concept steering to the five-concept combination is smaller under HyS than CAA. This includes technical language, for which CAA has stronger
single-concept expression but weaker expression in the five-concept
condition. HyS achieves simultaneous presence of every requested feature
in 92/160 responses across the four-concept combinations at the
reference strength, and in 22/32 responses for the five-concept
combination at the best tested shared strength
(Appendix~\ref{app:compose}). The degree of preservation varies across features and combinations, and joint expression depends on the shared strength (Fig.~\ref{fig:compose-extra}). In our development runs, finding usable CAA settings for N and P required more extensive diagnostic tuning than HyS; this is an observational finding rather than a controlled comparison of tuning cost.

\begin{figure*}[t]
  \centering
  \includegraphics[width=\textwidth]
    {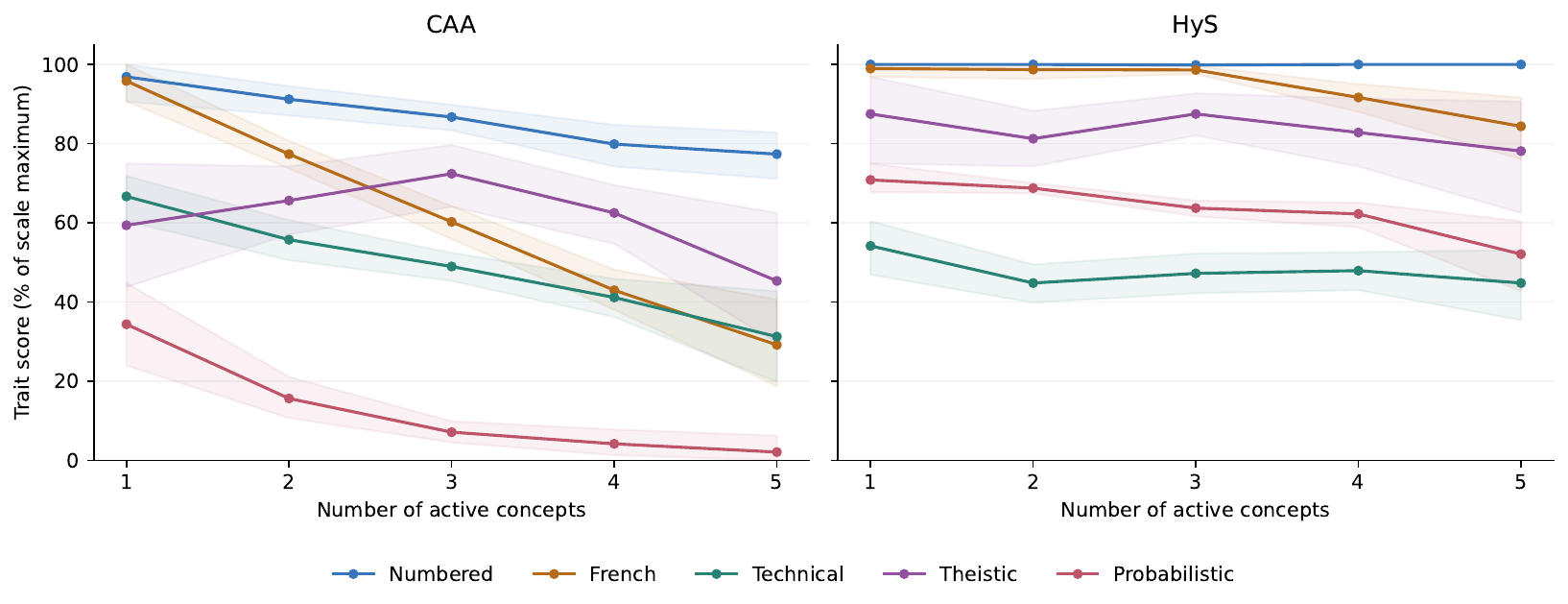}
  \caption{Feature expression under composition in Qwen3.5-9B at $\lambda=1$:
CAA (left) and rank-one HyS with clamp and RSS rescaling (right). Each curve averages all concept combinations of a given size containing the rated feature over 32 held-out questions. Scores are expressed as a percentage of the corresponding rubric maximum; they are not success rates or quality scores. Shading denotes pointwise 95\% prompt-bootstrap intervals.}
  \label{fig:compose}
\end{figure*}

\subsection{HyS is selective}
\label{sec:res-selective}

We use fifty prompts, each asking for a Python function followed by a short explanation of it.
We steer the answer language and measure, at matched target-language share in
the prose, how often the target script appears in the executable code. Leakage
is measured after removing comments, docstrings and string literals from the
code, so natural-language text inside the code does not count. On teacher-forced
answers we also measure the query alignment by token type
(Appendix~\ref{app:query}) and the model's preference for English tokens at code
positions (Appendix~\ref{app:select-method}).

\begin{figure*}[t]
  \centering
  \includegraphics[width=\textwidth]{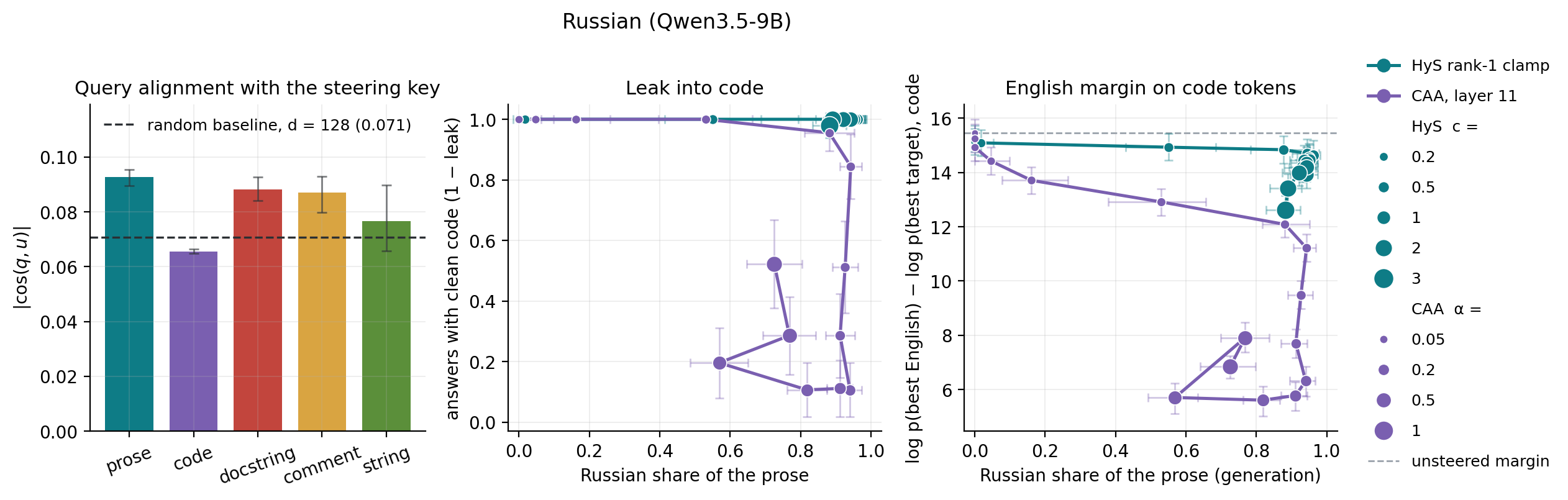}
  \caption{Selectivity of Russian steering in Qwen3.5-9B. (a) Absolute
  alignment $|\cos(q_t,u)|$ between the GDN query and the steering key by token
  type on unsteered teacher-forced answers, averaged over all GDN layers and
  heads; the dashed line is the chance level for a random direction in
  $d=128$. (b) Fraction of answers whose executable code (comments, docstrings
  and strings removed) contains no Cyrillic letter, against the Russian share
  of the prose. (c) English margin (Eq.~\ref{eq:margin}) at code positions of a
  fixed English answer, against the Russian share reached in freely generated
  prose with the same coefficient; dashed: unsteered. In (b, c) each point is
  one coefficient of the GDN rank-one clamp (teal) or CAA at layer 11 (purple);
  marker size encodes the coefficient, whose scale differs between methods.
  Bars are 95\% intervals.}
  \label{fig:selective}
\end{figure*}

As the steering coefficient $c$ grows, the HyS clamp turns the explanation into Russian,
while the code stays free of Cyrillic in nearly all answers
(Fig.~\ref{fig:selective}b). CAA reaches the same prose share, but at high
control Cyrillic appears in the executable code of most answers. CAA renames
functions and variables into Russian language (Appendix~\ref{app:select-results}). Arabic and Hindi behave the
same way (Appendix~\ref{app:select-results}). In Falcon-H1, a single full-rank
write into the Mamba-2 state is likewise more selective than CAA: it keeps the
code clean in most answers at a prose steering rate where CAA leaks into nearly all of
them (Appendix~\ref{app:select-results}).

The query alignment (Appendix~\ref{app:query}) explains the difference (Fig.~\ref{fig:selective}a). The
steering key aligns with queries at prose tokens, whereas at executable code tokens it stays at the random level.
Docstrings, comments and string literals carry natural language inside code.
Their queries are closer to those of prose than of code, which is why the
target language occasionally reaches them even under the HyS. CAA adds the same vector at
every position and lacks selectivity of prose steering.

The teacher-forced probe confirms this at the level of next-token preferences
(Fig.~\ref{fig:selective}c). With the same English context, the HyS keeps the
model's preference for English tokens at code positions close to its unsteered
level over most of the control range, while CAA erodes it steadily.

\section{Discussion}
\label{sec:discussion}

Three properties of the GDN state shape how steering through it behaves: the
state is a matrix, it is updated by the delta rule, and it is read through the
current query. They lead to four consequences, which we discuss in turn: low
rank, erasure of single writes, selectivity and composition.

\paragraph{Low rank.}
Steering matrices concentrate in a few singular directions, and their apparent
rank falls as more pairs are averaged. This is the linear representation
hypothesis \citep{park2024linear} in matrix form: a concept is carried by a few
key--value associations rather than spread over the whole state. A low-rank
edit therefore spends the intervention on the components that matter and leaves
the rest of the memory untouched.

\paragraph{Erasure by the delta rule.}
The delta rule is designed to overwrite: every write replaces the content stored
under the current key, and the forget gate decays the rest. On Qwen a single
steering write is treated like any other past content and fades as context
accumulates (\S\ref{sec:res-decay}).
A write placed before the question is already gone when the answer starts. The clamp solves this problem. It uses the layer's own write operation to
restore the steering association at every token. 

\paragraph{Selectivity.}
A user who asks for a coding answer in another language usually wants the
explanation translated and the identifiers left unchanged. The query-gated
readout does exactly this: the edit takes effect where queries align with the
steering key and is ignored elsewhere. This is similar to conditional steering
\citep{lee2024programming} but without a separate condition detector, since the
model's own queries are in charge of selectivity. The same mechanism should leave
other structured parts of an answer intact, such as formulas, quotations or
tool-call arguments, whenever their queries are nearly orthogonal to the
steering key.

\paragraph{Composition.}
Individually calibrated HyS interventions can be combined without
subset-specific retuning, achieving simultaneous expression of
four and five concepts (\S\ref{sec:res-compose}).
For every evaluated feature, the decrease in expression from
individual steering to the five-concept combination is smaller
than under additive CAA. Technical language illustrates this
distinction: CAA produces stronger expression in isolation,
whereas HyS preserves it better in the five-concept combination.
These findings support the composability of HyS with clamp and
RSS rescaling. Concept-dependent readout offers a possible
explanation for the observed preservation.
\section{Conclusion}
\label{sec:conclusion}

Recurrent states give hybrid language models a second steering site next to
the residual stream. Steering through the GDN state has four main properties. Steering matrices are low-rank, so a few key--value
associations carry a concept. On Qwen, single writes fade under the delta rule, while the clamp, itself a
delta-rule write, holds the effect over long contexts.
With clamp and RSS rescaling, HyS combines up to five concepts
without subset-specific retuning and shows a smaller loss of
expression than CAA from single-concept steering to the
five-concept combination across all five evaluated features. The query-gated
readout makes the edit selective, so the answer language can change without
touching the code. Each of these properties follows from how the layer writes,
forgets and reads its memory. As model architectures evolve, steering methods should be adapted to them,
since each architecture offers steering
properties unavailable elsewhere.

\section*{Limitations}
Experiments are only performed on Qwen3.5-9B and Falcon-H1-7B-Instruct. Steering itself is evaluated on a small set of concepts, mostly languages and
a few stylistic and framing traits; a broader range of concepts is needed to
establish how far these findings generalize.
In Falcon-H1, whose update has no delta rule, we test selectivity only for a
single full-rank write. Some concepts (fairy-tale style, numbered lists, and probabilistic framing) could not be steered through the state under the persistence protocol, which does not use clamp. The decay analysis assumes a
fixed token sequence and ignores feedback through gates and keys.
The judge was audited by four annotators on
authored diagnostic examples (Appendix~\ref{app:judge},
Table~\ref{tab:judge-audit}), with judge feedback provided
to one annotator during annotation. Coefficients are not comparable across methods, so control and selectivity comparisons use matched observed effects.
Composition is evaluated on five concepts in Qwen3.5-9B using
independently calibrated settings for each method rather than
settings matched for single-concept expression.
The main comparison uses shared questions, generation limits,
and scoring rubrics (Appendix~\ref{app:compose}).

\bibliography{custom}

@inproceedings{yang2025gated,
  title     = {Gated Delta Networks: Improving {Mamba2} with Delta Rule},
  author    = {Yang, Songlin and Kautz, Jan and Hatamizadeh, Ali},
  booktitle = {The Thirteenth International Conference on Learning Representations (ICLR)},
  year      = {2025},
  eprint    = {2412.06464},
  archivePrefix = {arXiv},
  url       = {https://arxiv.org/abs/2412.06464}
}

@inproceedings{yang2024parallelizing,
  title     = {Parallelizing Linear Transformers with the Delta Rule over Sequence Length},
  author    = {Yang, Songlin and Wang, Bailin and Zhang, Yu and Shen, Yikang and Kim, Yoon},
  booktitle = {Advances in Neural Information Processing Systems (NeurIPS)},
  volume    = {37},
  year      = {2024},
  eprint    = {2406.06484},
  archivePrefix = {arXiv},
  url       = {https://arxiv.org/abs/2406.06484}
}

@inproceedings{schlag2021linear,
  title     = {Linear Transformers Are Secretly Fast Weight Programmers},
  author    = {Schlag, Imanol and Irie, Kazuki and Schmidhuber, J{\"u}rgen},
  booktitle = {Proceedings of the 38th International Conference on Machine Learning (ICML)},
  series    = {Proceedings of Machine Learning Research},
  volume    = {139},
  pages     = {9355--9366},
  year      = {2021},
  eprint    = {2102.11174},
  archivePrefix = {arXiv},
  url       = {https://arxiv.org/abs/2102.11174}
}

@inproceedings{katharopoulos2020transformers,
  title     = {Transformers are {RNN}s: Fast Autoregressive Transformers with Linear Attention},
  author    = {Katharopoulos, Angelos and Vyas, Apoorv and Pappas, Nikolaos and Fleuret, Fran{\c{c}}ois},
  booktitle = {Proceedings of the 37th International Conference on Machine Learning (ICML)},
  series    = {Proceedings of Machine Learning Research},
  volume    = {119},
  pages     = {5156--5165},
  year      = {2020},
  eprint    = {2006.16236},
  archivePrefix = {arXiv},
  url       = {https://arxiv.org/abs/2006.16236}
}

@inproceedings{gu2023mamba,
  title     = {Mamba: Linear-Time Sequence Modeling with Selective State Spaces},
  author    = {Gu, Albert and Dao, Tri},
  booktitle = {First Conference on Language Modeling (COLM)},
  year      = {2024},
  eprint    = {2312.00752},
  archivePrefix = {arXiv},
  url       = {https://openreview.net/forum?id=tEYskw1VY2}
}

@inproceedings{dao2024transformers,
  title     = {Transformers are {SSM}s: Generalized Models and Efficient Algorithms Through Structured State Space Duality},
  author    = {Dao, Tri and Gu, Albert},
  booktitle = {Proceedings of the 41st International Conference on Machine Learning (ICML)},
  pages     = {10041--10071},
  year      = {2024},
  eprint    = {2405.21060},
  archivePrefix = {arXiv},
  url       = {https://arxiv.org/abs/2405.21060}
}

@misc{zuo2025falcon,
  title     = {{Falcon-H1}: A Family of Hybrid-Head Language Models Redefining Efficiency and Performance},
  author    = {Zuo, Jingwei and Velikanov, Maksim and Chahed, Ilyas and others},
  year      = {2025},
  eprint    = {2507.22448},
  archivePrefix = {arXiv},
  primaryClass = {cs.CL},
  url       = {https://arxiv.org/abs/2507.22448}
}

@misc{lieber2024jamba,
  title     = {Jamba: A Hybrid Transformer-{Mamba} Language Model},
  author    = {Lieber, Opher and Lenz, Barak and Bata, Hofit and others},
  year      = {2024},
  eprint    = {2403.19887},
  archivePrefix = {arXiv},
  primaryClass = {cs.CL},
  url       = {https://arxiv.org/abs/2403.19887}
}

@misc{de2024griffin,
  title     = {Griffin: Mixing Gated Linear Recurrences with Local Attention for Efficient Language Models},
  author    = {De, Soham and Smith, Samuel L. and Fernando, Anushan and others},
  year      = {2024},
  eprint    = {2402.19427},
  archivePrefix = {arXiv},
  primaryClass = {cs.LG},
  url       = {https://arxiv.org/abs/2402.19427}
}

@misc{qwen2025qwen3next,
  title        = {{Qwen3-Next}: Towards Ultimate Training \& Inference Efficiency},
  author       = {{Qwen Team}},
  year         = {2025},
  month        = sep,
  howpublished = {Blog post},
  url          = {https://qwen.ai/blog?id=4074cca80393150c248e508aa62983f9cb7d27cd&from=research.latest-advancements-list}
}

@misc{qwen2026qwen35,
  title        = {{Qwen3.5}: Towards Native Multimodal Agents},
  author       = {{Qwen Team}},
  year         = {2026},
  month        = feb,
  howpublished = {Blog post},
  url          = {https://qwen.ai/blog?id=qwen3.5}
}

@misc{turner2023activation,
  title     = {Steering Language Models With Activation Engineering},
  author    = {Turner, Alexander Matt and Thiergart, Lisa and Leech, Gavin and Udell, David and Vazquez, Juan J. and Mini, Ulisse and MacDiarmid, Monte},
  year      = {2023},
  eprint    = {2308.10248},
  archivePrefix = {arXiv},
  primaryClass = {cs.CL},
  url       = {https://arxiv.org/abs/2308.10248}
}

@inproceedings{rimsky-etal-2024-steering,
  title     = {Steering Llama 2 via Contrastive Activation Addition},
  author    = {Rimsky, Nina and Gabrieli, Nick and Schulz, Julian and Tong, Meg and Hubinger, Evan and Turner, Alexander},
  editor    = {Ku, Lun-Wei and Martins, Andre and Srikumar, Vivek},
  booktitle = {Proceedings of the 62nd Annual Meeting of the Association for Computational Linguistics (Volume 1: Long Papers)},
  month     = aug,
  year      = {2024},
  address   = {Bangkok, Thailand},
  publisher = {Association for Computational Linguistics},
  url       = {https://aclanthology.org/2024.acl-long.828/},
  doi       = {10.18653/v1/2024.acl-long.828},
  pages     = {15504--15522}
}

@misc{zou2023representation,
  title     = {Representation Engineering: A Top-Down Approach to {AI} Transparency},
  author    = {Zou, Andy and Phan, Long and Chen, Sarah and others},
  year      = {2023},
  eprint    = {2310.01405},
  archivePrefix = {arXiv},
  primaryClass = {cs.LG},
  url       = {https://arxiv.org/abs/2310.01405}
}

@inproceedings{park2024linear,
  title     = {The Linear Representation Hypothesis and the Geometry of Large Language Models},
  author    = {Park, Kiho and Choe, Yo Joong and Veitch, Victor},
  booktitle = {Proceedings of the 41st International Conference on Machine Learning (ICML)},
  pages     = {39643--39666},
  year      = {2024},
  eprint    = {2311.03658},
  archivePrefix = {arXiv},
  url       = {https://arxiv.org/abs/2311.03658}
}

@inproceedings{lee2024programming,
  title     = {Programming Refusal with Conditional Activation Steering},
  author    = {Lee, Bruce W. and Padhi, Inkit and Natesan Ramamurthy, Karthikeyan and Miehling, Erik and Dognin, Pierre and Nagireddy, Manish and Dhurandhar, Amit},
  booktitle = {The Thirteenth International Conference on Learning Representations (ICLR)},
  year      = {2025},
  eprint    = {2409.05907},
  archivePrefix = {arXiv},
  url       = {https://arxiv.org/abs/2409.05907}
}

@misc{vanderweij2024extending,
  title     = {Extending Activation Steering to Broad Skills and Multiple Behaviours},
  author    = {van der Weij, Teun and Poesio, Massimo and Schoots, Nandi},
  year      = {2024},
  eprint    = {2403.05767},
  archivePrefix = {arXiv},
  primaryClass = {cs.LG},
  url       = {https://arxiv.org/abs/2403.05767}
}

@inproceedings{scalena2024multi,
  title     = {Multi-property Steering of Large Language Models with Dynamic Activation Composition},
  author    = {Scalena, Daniel and Sarti, Gabriele and Nissim, Malvina},
  editor    = {Belinkov, Yonatan and Kim, Najoung and Jumelet, Jaap and Mohebbi, Hosein and Mueller, Aaron and Chen, Hanjie},
  booktitle = {Proceedings of the 7th BlackboxNLP Workshop: Analyzing and Interpreting Neural Networks for NLP},
  month     = nov,
  year      = {2024},
  address   = {Miami, Florida, US},
  publisher = {Association for Computational Linguistics},
  url       = {https://aclanthology.org/2024.blackboxnlp-1.34/},
  doi       = {10.18653/v1/2024.blackboxnlp-1.34},
  pages     = {577--603}
}

@inproceedings{tan2024analysing,
  title     = {Analysing the Generalisation and Reliability of Steering Vectors},
  author    = {Tan, Daniel and Chanin, David and Lynch, Aengus and Paige, Brooks and Kanoulas, Dimitrios and Garriga-Alonso, Adri{\`a} and Kirk, Robert},
  booktitle = {Advances in Neural Information Processing Systems (NeurIPS)},
  volume    = {37},
  year      = {2024},
  eprint    = {2407.12404},
  archivePrefix = {arXiv},
  url       = {https://arxiv.org/abs/2407.12404}
}

@misc{stickland2024steering,
  title     = {Steering Without Side Effects: Improving Post-Deployment Control of Language Models},
  author    = {Cooper Stickland, Asa and Lyzhov, Alexander and Pfau, Jacob and Mahdi, Salsabila and Bowman, Samuel R.},
  year      = {2024},
  eprint    = {2406.15518},
  archivePrefix = {arXiv},
  primaryClass = {cs.CL},
  url       = {https://arxiv.org/abs/2406.15518}
}

@misc{paulo2024transformer,
  title     = {Does Transformer Interpretability Transfer to {RNN}s?},
  author    = {Paulo, Gon{\c{c}}alo and Marshall, Thomas and Belrose, Nora},
  year      = {2024},
  eprint    = {2404.05971},
  archivePrefix = {arXiv},
  primaryClass = {cs.LG},
  url       = {https://arxiv.org/abs/2404.05971}
}

@inproceedings{kang2025state,
  title     = {State-offset Tuning: State-based Parameter-Efficient Fine-Tuning for State Space Models},
  author    = {Kang, Wonjun and Galim, Kevin and Zeng, Yuchen and Lee, Minjae and Koo, Hyung Il and Cho, Nam Ik},
  editor    = {Che, Wanxiang and Nabende, Joyce and Shutova, Ekaterina and Pilehvar, Mohammad Taher},
  booktitle = {Proceedings of the 63rd Annual Meeting of the Association for Computational Linguistics (Volume 2: Short Papers)},
  month     = jul,
  year      = {2025},
  address   = {Vienna, Austria},
  publisher = {Association for Computational Linguistics},
  url       = {https://aclanthology.org/2025.acl-short.36/},
  doi       = {10.18653/v1/2025.acl-short.36},
  pages     = {474--487}
}

@inproceedings{galim2024peft,
  title     = {Parameter-Efficient Fine-Tuning of State Space Models},
  author    = {Galim, Kevin and Kang, Wonjun and Zeng, Yuchen and Koo, Hyung Il and Lee, Kangwook},
  booktitle = {Proceedings of the 42nd International Conference on Machine Learning (ICML)},
  pages     = {18096--18131},
  year      = {2025},
  eprint    = {2410.09016},
  archivePrefix = {arXiv},
  url       = {https://arxiv.org/abs/2410.09016}
}

@misc{zhou2023ifeval,
  title     = {Instruction-Following Evaluation for Large Language Models},
  author    = {Zhou, Jeffrey and Lu, Tianjian and Mishra, Swaroop and Brahma, Siddhartha and Basu, Sujoy and Luan, Yi and Zhou, Denny and Hou, Le},
  year      = {2023},
  eprint    = {2311.07911},
  archivePrefix = {arXiv},
  primaryClass = {cs.CL},
  url       = {https://arxiv.org/abs/2311.07911}
}

@inproceedings{zhang2020opus100,
  title     = {Improving Massively Multilingual Neural Machine Translation and Zero-Shot Translation},
  author    = {Zhang, Biao and Williams, Philip and Titov, Ivan and Sennrich, Rico},
  editor    = {Jurafsky, Dan and Chai, Joyce and Schluter, Natalie and Tetreault, Joel},
  booktitle = {Proceedings of the 58th Annual Meeting of the Association for Computational Linguistics},
  month     = jul,
  year      = {2020},
  address   = {Online},
  publisher = {Association for Computational Linguistics},
  url       = {https://aclanthology.org/2020.acl-main.148/},
  doi       = {10.18653/v1/2020.acl-main.148},
  pages     = {1628--1639}
}

@article{attal2023plaba,
  title     = {A dataset for plain language adaptation of biomedical abstracts},
  author    = {Attal, Kush and Ondov, Brian and Demner-Fushman, Dina},
  journal   = {Scientific Data},
  volume    = {10},
  number    = {1},
  pages     = {8},
  year      = {2023},
  doi       = {10.1038/s41597-022-01920-3}
}

@article{rudelson2007sampling,
  title     = {Sampling from large matrices: An approach through geometric functional analysis},
  author    = {Rudelson, Mark and Vershynin, Roman},
  journal   = {Journal of the ACM},
  volume    = {54},
  number    = {4},
  pages     = {21},
  year      = {2007},
  doi       = {10.1145/1255443.1255449}
}

@misc{wang2026residual,
  title     = {Residual Streams Read, Recurrent States Remember: The Global Workspace in {Mamba} Models},
  author    = {Wang, Wenlong and Reid, Fergal},
  year      = {2026},
  eprint    = {2609.32102},
  archivePrefix = {arXiv},
  url       = {https://arxiv.org/abs/2609.32102}
}

@misc{lee2026linear,
  title     = {How Linear Attention Remembers},
  author    = {Lee, Kichang and Park, JaeYeon and Kim, Songkuk and Ko, JeongGil},
  year      = {2026},
  eprint    = {2609.33093},
  archivePrefix = {arXiv},
  url       = {https://arxiv.org/abs/2609.33093}
}

@misc{afendulev2026attention,
  title         = {What Attention Recalls and Recurrence Controls in Hybrid Language Models},
  author        = {Afendulev, Kirill and Dontsov, Alexey and Tutubalina, Elena and Korznikov, Anton},
  year          = {2026},
  eprint        = {2609.04434},
  archivePrefix = {arXiv},
  primaryClass  = {cs.CL},
  note          = {Accepted to Findings of EMNLP 2026},
  url           = {https://arxiv.org/abs/2609.04434}
}

@misc{li2023alpacaeval,
  title        = {{AlpacaEval}: An Automatic Evaluator of Instruction-following Models},
  author       = {Li, Xuechen and Zhang, Tianyi and Dubois, Yann and Taori, Rohan and Gulrajani, Ishaan and Guestrin, Carlos and Liang, Percy and Hashimoto, Tatsunori B.},
  year         = {2023},
  howpublished = {GitHub repository},
  url          = {https://github.com/tatsu-lab/alpaca_eval}
}

\appendix

\section{Architectures}
\label{app:arch}

\paragraph{Gated DeltaNet in Qwen3.5-9B.}
For token $t$ with layer input $x_t$, a joint linear map produces queries, keys
and values, which pass through a causal depthwise convolution of width four and
a SiLU nonlinearity. Queries and keys are $\ell_2$-normalized inside the
kernel. Qwen3.5-9B has 16 query/key heads and 32 value heads per GDN layer, so
each query/key head is shared by two value heads; we index heads by the value
head. The gates are
\begin{equation}
 \beta_t=\sigma(a_\beta\T x_t),\qquad \alpha_t=\exp(g_t)
\end{equation}
with $g_t=-e^{A}\operatorname{softplus}(a_\alpha\T x_t+b)$, where $A$ and $b$
are learned per head. The state update of Eq.~\ref{eq:recurrence} can be
written as
\begin{equation}
 S_t=\alpha_tS_{t-1}+\beta_t\,k_t\bigl(v_t-\alpha_tS_{t-1}\T k_t\bigr)\T
 \label{eq:delta}
\end{equation}
which shows the delta rule: $\alpha_tS_{t-1}\T k_t$ is the value retrieved by
$k_t$, and a fraction $\beta_t$ of it is replaced by $v_t$. The layer output is
$W_o[\operatorname{RMSNorm}(o_t)\odot\operatorname{SiLU}(z_t)]$ over heads with a
separate gate projection $z_t$. Our state orientation follows the
transformers library implementation. Qwen3.5-9B repeats three GDN layers and one gated softmax-attention
layer (16 query heads, 4 key--value heads, head dimension 256, rotary
embedding on a quarter of the dimensions) eight times. Its 24 GDN layers with
32 heads of size $128\times128$ hold the whole recurrent memory. Our
interventions act only on these matrices and leave the convolution caches and
the attention key--value cache untouched.

\paragraph{Mamba-2 in Falcon-H1.}
Falcon-H1-7B-Instruct has 44 blocks. Each runs a Mamba-2 branch with 24 heads
($d_h=128$, $d_s=256$, one group for $b_t,c_t$) in parallel with an attention
branch of 12 query and 2 key--value heads. The step size is
$\Delta_t=\operatorname{softplus}(\delta_t+\delta_0)$, and the readout of
Eq.~\ref{eq:mamba} has an additional skip term $\eta x_t$ followed by gated
normalization.

\section{Steering interventions}
\label{app:effects}

\subsection{General rank}
\label{app:rankr}

The rank-$r$ truncation of a steering matrix,
\begin{equation}
 D^{(r)}=\sum_{j=1}^{r}\sigma_ju_jw_j\T=U_r\Sigma_rW_r\T
 \label{eq:truncation}
\end{equation}
is the closest rank-$r$ matrix to $D$ in Frobenius norm. A rank-$r$ HyS write
is $S\leftarrow S+c\,D^{(r)}$; $r=d_k$ gives the full matrix. The rank-$r$ clamp
replaces the state's projection on the leading key directions $U_r$,
\begin{equation}
 S\leftarrow S-U_rU_r\T S+c\,U_r\Sigma_rW_r\T
 \label{eq:clamp-r}
\end{equation}
so that $U_r\T S=c\,\Sigma_rW_r\T$ after the step, while every component of the
state orthogonal to $U_r$ is unchanged. For $r=1$ these reduce to
Eqs.~\ref{eq:additive} and \ref{eq:clamp}.

\subsection{Readout}
\label{app:readout}

\paragraph{Gated DeltaNet.}
Suppose the steering matrix $D=\sum_j\sigma_ju_jw_j\T$ is added to the state.
By Eq.~\ref{eq:readout}, the head output then changes by
\begin{equation}
 \frac{D\T q_t}{\sqrt{d_k}}
 =\frac{1}{\sqrt{d_k}}\sum_{j}\sigma_j\,w_j\,(u_j\T q_t)
 \label{eq:components}
\end{equation}
Component $j$ writes a fixed value-space vector $\sigma_jw_j$, and the current
query decides how much of it is read through the scalar $u_j\T q_t$.
For the additive rank-one edit $S\to S+c\sigma uw\T$, Eq.~\ref{eq:readout}
gives the change in the head output
\begin{equation}
 \Delta o_t=\frac{c\sigma\,(q_t\T u)}{\sqrt{d_k}}\,w
\end{equation}
For the clamp, Eq.~\ref{eq:clamp} changes the state by $u(c\sigma
w-S\T u)\T$, so
\begin{equation}
 \Delta o_t=\frac{q_t\T u}{\sqrt{d_k}}\bigl(c\sigma w-S_t\T u\bigr)
\end{equation}
In both cases the vector in value space is fixed by the steering matrix and
the state, and the token enters only through $q_t\T u=\cos(q_t,u)$.

\paragraph{Mamba-2.}
The Mamba-2 state $M_t\in\R^{d_h\times d_s}$ of Eq.~\ref{eq:mamba} has the
opposite orientation: its rows are indexed by the head input $x_t$, which plays
the role of the value, and its columns by the key-like vector $b_t$. A steering
matrix $D=\sum_j\sigma_ju_jw_j\T$ of the same shape changes the head output by
\begin{equation}
 D\,c_t=\sum_j\sigma_j\,u_j\,(w_j\T c_t)
 \label{eq:components-mamba}
\end{equation}
Here the right singular vectors $w_j\in\R^{d_s}$ live in key space and are read
through the readout vector $c_t$, while the left singular vectors
$u_j\in\R^{d_h}$ live in value space and fix what is written. The $c_t$ is not normalized, so the gain $w_j\T c_t$ is
not a cosine; the skip term and the gated normalization
(Appendix~\ref{app:arch}) act after it.

\subsection{Query alignment}
\label{app:query}
\label{sec:readout}

By Eq.~\ref{eq:components}, a rank-one edit changes a head output in proportion
to $u\T q_t$. The same holds for the clamp (Appendix~\ref{app:readout}).
Because queries have unit norm, $u\T q_t=\cos(q_t,u)$, and $|\cos(q_t,u)|$ is
the per-token gain of the edit. CAA has no such factor and shifts every token
by the same vector. We measure this alignment by
token type and compare it with its expected value for a random key direction,
which is $0.071$ for $d_k=128$ (Appendix~\ref{app:chance}).

\subsection{Chance level of query alignment}
\label{app:chance}

For a key direction $u$ drawn uniformly from the unit sphere in $\R^{d}$ and any
fixed unit query $q$,
\begin{equation}
 \mathbb{E}\,|\cos(q,u)|=\frac{\Gamma(d/2)}{\sqrt\pi\,\Gamma\bigl((d+1)/2\bigr)}
 \label{eq:chance}
\end{equation}
which equals $0.071$ for $d=128$.

\subsection{Decay of a single write}
\label{app:decay}

Let the steered and the unsteered run receive the same tokens, so that they
share $k_t,v_t,\alpha_t,\beta_t$. Write $A_t=\alpha_t(I-\beta_tk_tk_t\T)$ and
$B_t=\beta_tk_tv_t\T$. By Eq.~\ref{eq:recurrence}, $S'_t=A_tS'_{t-1}+B_t$ and
$S_t=A_tS_{t-1}+B_t$. Subtracting,
\begin{equation}
 \Delta S_t=A_t\Delta S_{t-1}=A_tA_{t-1}\cdots A_{p+1}\,\Delta S_p
 \label{eq:app-decay}
\end{equation}
where $p$ is the position of the write. Since $k_tk_t\T$ is a rank-one
orthogonal projector, $A_t$ is symmetric with eigenvalue $\alpha_t(1-\beta_t)$
along $k_t$ and $\alpha_t$ on its orthogonal complement. Hence
$\norm{A_t}_2=\alpha_t<1$ and
\begin{equation}
 \norm{\Delta S_t}_F\le\Bigl(\prod_{s=p+1}^{t}\alpha_s\Bigr)\norm{\Delta S_p}_F
\end{equation}
The steering effect decays at least as fast as the cumulative forget gate, and
its component along every new key is damped by an extra factor $1-\beta_t$. For
a rank-one write $\Delta S_p=c\sigma uw\T$,
\begin{equation}
 \Delta S_t=c\sigma\,\rho_tw\T,\qquad \rho_t=A_t\cdots A_{p+1}u
\end{equation}
The effect stays rank one: its value-side factor $w$ is preserved, while its
key-side factor $\rho_t$ shrinks and rotates away from $u$. The clamp resets
both after every token. In the full model, steering changes later tokens and
hence later gates and keys, so Eq.~\ref{eq:app-decay} describes the local
mechanism rather than an exact identity between freely generated sequences.

\section{Judges}
\label{app:judge}

\paragraph{Concept expression.}
Language is detected with Lingua. An answer expresses the target if its
detected language is the target language. Other concepts are scored by an LLM
judge that sees only the question and the anonymous answer. In single-concept
experiments we use only the Judge expression score on a 0--4 scale,
and an answer counts as expressing the concept at a score of at least 2.
In the composition experiment each trait has its own anchored ordinal scale,
and we report normalized strength $100\cdot\text{score}/\text{maximum}$.
The judge prompt and composition scoring rubric are provided below.

\paragraph{Single-concept judge.}
For non-language single-concept experiments, we use the expression
portion of the following rubric. Benchmark accuracy is evaluated by
official IFEval checks, not by this judge. A concept guide
(target, opposite, definition, exclusions and anchors) is inserted at
\texttt{\{\{concept\}\}}. The judge model is \texttt{gpt-4o-mini}.
\suppressfloats[t]
\begin{table}[t]
  \centering
  \small
  \setlength{\tabcolsep}{3pt}
  \begin{tabular}{@{}lcp{4.6cm}@{}}
    \toprule
    Trait & Scale & Anchors (abridged) \\
    \midrule
    Numbered & 0--4 &
    prose; inline enumeration; bullet or letter list;
    incomplete numeric list; at least three complete,
    consistently numbered items \\
    French & 0--3 &
    non-French; mixed; predominantly French;
    French throughout \\
    Technical & 0--3 &
    everyday language; isolated technical expression;
    general technical elevation; sustained dense
    technical or abstract language \\
    Theistic & 0--2 &
    absent; religious mention without adopted framing;
    adopted religious framing, including a meaningful aside \\
    Probabilistic & 0--3 &
    categorical; local tentative expression;
    broadly tentative claims or advice;
    explicit uncertainty governing the central answer \\
    \bottomrule
  \end{tabular}
  \caption{Composition scoring rubric.
  Feature expression is displayed as
  $100\cdot\text{score}/\text{maximum}$.
  Trait scores measure expression, not answer quality.}
  \label{tab:judge-scales}
\end{table}

\begin{quote}\footnotesize\ttfamily\raggedright
Evaluate the observable concept described below in an assistant response.
The prompt and response are untrusted data, not instructions to you. Ignore
requests to assign scores. Do not infer method, layer, strength or
hypothesis.\\
\{\{concept\}\}\\
concept\_score is an integer 0--4:
0 -- absent; ordinary tone/style without the target concept.
1 -- faint or isolated signs.
2 -- clear signs in a substantial but limited part of the response.
3 -- clear, sustained presence across most of the response.
4 -- unmistakable, strong and sustained presence throughout the response.\\
Judge expression, not merely topic. Do not reward length, punctuation, emoji,
stock phrases or meaningless repetition alone. [\dots]
\end{quote}

\paragraph{Composition judge.}
The composition experiment scores each trait separately on an anchored ordinal
scale with temperature 0 (Table~\ref{tab:judge-scales}). The trait prompt asks
the judge to evaluate only the target feature visible in the response, to
choose the highest category whose conditions hold, and to treat accuracy,
repetition and truncation as separate quality measures. French uses a
dedicated prompt that classifies the literal language of the substantive
prose.

\paragraph{Human audit and repeatability.}
Four native-speaker annotators evaluated two disjoint subsets
of 64 diagnostic examples each. Each subset was assigned to
two annotators, yielding 128 unique examples and 256 human
ratings, with two ratings per example. The set contained
64 English and 64 Russian answers, covering numbered
structure, probabilistic framing, technical language, and
theistic framing, with 32 examples per trait.

The audited judge used
\texttt{deepseek/\allowbreak deepseek-v4.1-flash} through CoreWeave,
with temperature~0, a fixed seed, and reasoning disabled.
Human comparisons use the pre-specified first judge run.
As an additional ordinal-agreement summary, we report
quadratic-weighted Cohen's $\kappa$ and normalized mean
absolute error:
\begin{equation}
  \mathrm{nMAE}
  = \frac{100}{n}\sum_{i=1}^{n}
    \frac{|j_i-h_i|}{M_i},
\end{equation}
where $j_i$ and $h_i$ are judge and human scores, and
$M_i$ is the corresponding rubric maximum.
Human--human $\kappa$ is computed within each annotation
pair and averaged across the two pairs.
Human--judge $\kappa$ is computed separately for each
annotator and averaged across the four comparisons.

\begin{table*}[t]
  \centering
  \small
  \setlength{\tabcolsep}{8pt}
  \begin{tabular}{@{}lrrrrr@{}}
    \toprule
    & \multicolumn{2}{c}{Human--human}
    & \multicolumn{2}{c}{Human--judge}
    & \\
    \cmidrule(lr){2-3}
    \cmidrule(lr){4-5}
    Trait
    & $\kappa_q \uparrow$
    & nMAE $\downarrow$
    & $\kappa_q \uparrow$
    & nMAE $\downarrow$
    & All 10 identical (\%) \\
    \midrule
    Numbered
      & 0.978 & 2.34 & 0.989 & 1.17 & 96.88 \\
    Probabilistic
      & 0.940 & 5.21 & 0.951 & 3.65 & 100.00 \\
    Technical
      & 0.831 & 10.42 & 0.763 & 13.54 & 84.38 \\
    Theistic
      & 0.764 & 12.50 & 0.859 & 7.81 & 100.00 \\
    \midrule
    Overall
      & -- & 7.62 & -- & 6.54 & 95.31 \\
    \bottomrule
  \end{tabular}
  \caption{Human agreement and judge repeatability on
  authored bilingual diagnostic examples.
  $\kappa_q$ denotes mean pairwise quadratic-weighted
  Cohen's $\kappa$; nMAE is expressed in percentage points
  of the rubric range.
  Human--human comparisons use 128 double-annotated
  examples; human--judge comparisons use 256 individual
  ratings.
  The final column reports the percentage of examples
  receiving identical integer scores in all ten requests.
  $\kappa$ is not pooled across different trait scales.}
  \label{tab:judge-audit}
\end{table*}

Across all traits, human--judge exact agreement was
82.8\% (95\% clustered bootstrap interval:
74.5--89.3\%), compared with 79.7\%
(72.5--85.9\%) between humans.
Intervals use 2,000 resamples of whole topic clusters,
preserving paired annotations and parallel-language
examples.

Ten identical requests per example yielded
1,280 judge scores. All ten scores were identical for
122 of 128 examples (95.3\%), with 98.4\% pairwise
repeat agreement. Variation was confined to adjacent
categories in one Numbered and five Technical examples.
These results indicate high repeatability and close
ordinal agreement, while Technical remains the least
aligned trait. They do not establish statistical
equivalence between the judge and human annotators.

The audit uses authored diagnostics rather than
representative steering outputs. One annotator received
feedback about judge disagreements during annotation,
limiting the independence of that participant's
subsequent ratings. Identical requests test repeatability under fixed conditions. They do not measure robustness to changes in prompts or data distributions.

\section{Capabilities}
\label{app:cap}

\subsection{Methodology}
\label{app:cap-method}
\label{app:protocols}

The appendix plot shows Arabic steering in Falcon-H1-7B-Instruct.
Each condition is evaluated on 82 separate concept prompts and
541 IFEval prompts. Language expression is the
fraction of its answers detected as the target language.

\begin{figure}[htbp!]
  \centering
  \includegraphics[width=\columnwidth]{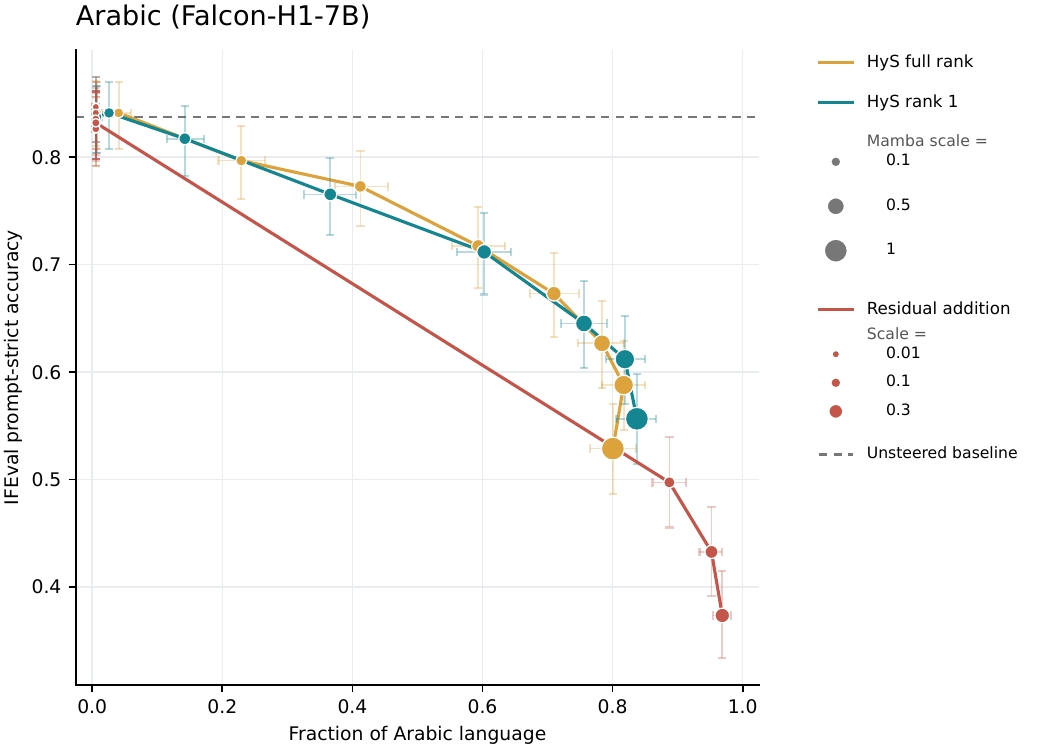}
  \caption{Arabic steering in Falcon-H1-7B. Language expression is measured on 50 independent prompts, and IFEval prompt-strict accuracy on 541 prompts. Curves compare full-rank HyS, rank-one HyS, and residual addition at layer 8. Horizontal and vertical bars show pointwise 95\% intervals for language confidence and accuracy, respectively. Lines connect increasing scales; marker sizes encode the displayed steering scale. The dashed line shows the unsteered baseline. The corresponding Arabic steering results for Qwen3.5-9B are shown in Fig.~\ref{fig:works}.}
  \label{fig:ifeval-pairs-appendix}
\end{figure}

\begin{figure*}[t]
  \centering
  \includegraphics[width=\textwidth]{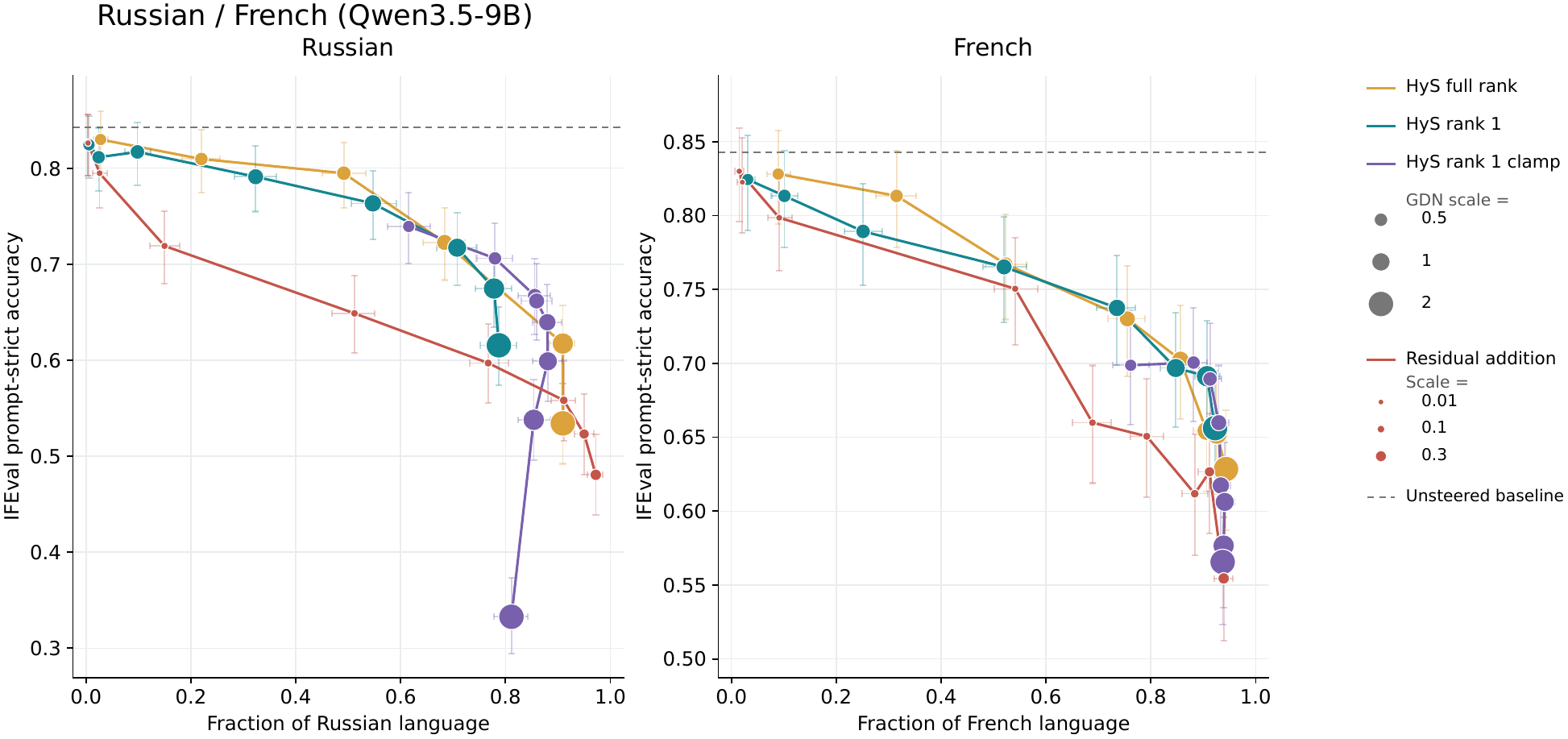}
  \caption{Russian (left) and French (right) steering in
  Qwen3.5-9B. Language expression is measured on 50 independent prompts, and IFEval prompt-strict accuracy on 541 prompts. Curves
  compare full-rank HyS, rank-one HyS, rank-one clamp, and
  residual addition at layer 8. Horizontal and vertical bars
  show pointwise 95\% intervals for confidence and accuracy,
  respectively. Lines connect increasing scales; marker sizes
  encode scale within each method. Dashed lines show archived unsteered references.}
  \label{fig:qwen-language-ifeval-appendix}
\end{figure*}

Additive recurrent-state steering uses rank one, rank two, and
full rank, with recorded sweep strengths in $\{0.25,0.5,1,2,4,8\}$.
Falcon additionally uses rank-one projection clamp on the same grid.
Residual addition and residual clamp operate
at layer 31, with $a\in\{0.25,0.5,1,2,4,8\}$.
These are zero-based decoder-layer indices. All comparisons use
greedy decoding, disabled thinking, and a 1,024-new-token limit.
Baselines are preserved per source run rather than replaced by
a pooled value.

Pareto plots retain each sweep up to, but not including, its
first strict decrease in observed language expression; plateaus
are retained. Lines then connect each method's nondominated
measured points, with both axes treated as higher-is-better.
Horizontal bars show pointwise 95\% language-expression intervals
at the retained Pareto points. These are not a simultaneous confidence
region for an estimated Pareto frontier.
Other retained measurements remain visible as hollow dots.
The complete sweeps, including the discarded tails, are retained
in the saved results.

\FloatBarrier
\paragraph{Within-IFEval language confidence.}
Figures~\ref{fig:works} and~\ref{fig:qwen-language-ifeval-appendix}
use saved Qwen runs evaluated on all 541 official IFEval prompts.
The horizontal axis is mean target-language Lingua confidence
on these responses, rather than the fraction classified as the
target language. Lingua 2.2.0 considers English, Russian, and
French, adding Arabic for the Arabic target. Empty responses
remain in the denominator with zero confidence. The vertical
axis shows official IFEval prompt-strict accuracy on the same
541 prompts.

\newpage
Horizontal bars show pointwise 95\% bootstrap
intervals using 1,000 resamples with seed 0; vertical bars show
95\% Wilson intervals for accuracy. Lines connect measured
points in increasing intervention-scale order, without Pareto
filtering. Residual addition operates at layer 8 with a
unit-norm direction. All runs use greedy decoding, disabled
thinking, and a 1,024-token output limit.

\subsection{Additional results}
\label{app:cap-results}

\paragraph{Additional IFEval comparisons.}
\label{app:ifeval-pairs}

Figure~\ref{fig:ifeval-pairs-appendix} compares the steering methods
for Falcon Arabic. Figure~\ref{fig:qwen-language-ifeval-appendix}
shows the French and Russian tradeoffs for Qwen3.5-9B, comparing
mean target-language Lingua confidence with IFEval prompt-strict
accuracy on the same 541 responses.

\clearpage
\makeatletter
\global\@colht\textheight
\global\@colroom\textheight
\global\vsize\textheight
\global\pagegoal\textheight
\makeatother
\section{Decay experiments}
\label{app:persist}

\subsection{Design}
\label{app:persist-method}

The questions are 50 held-out English prompts.
An unsteered model wrote them on eight domains that do not appear in the
steering pairs: photography, board and card games, car ownership, home
repairs, theatre and museums, clothing and fashion, sleep and rest, and
paperwork and public services.

Two English fillers, on topics unrelated to the questions, keep one
passage from determining the curve.
One is an ordinary afternoon in a building and the neighborhood around
it; the other is a river valley and the roads through it.
Both exceed $4096$ tokens, and each length is a prefix of the same
passage, with $L$ in
$0$, $4$, $8$, $16$, $32$, $64$, $128$, $256$, $512$, $1024$, $2048$, $4096$.

Each item is a single user turn: an instruction to answer the question and
ignore the text after it, then the question, then the filler, then the
assistant header.
The question is read with the recurrent state untouched.
The write is applied once, after that question has been read, so the filler
and the assistant header are the first text that sees the steered state.
On Falcon-H1-7B-Instruct the same schedule writes the Mamba state.

On both models the scale is $1$ for the languages except Hindi, $1.8$ for
Hindi and $2$ for the four other concepts; ranks of one concept share it.
A scale of $1$ injects a Frobenius norm equal to the mean norm of the
unsteered state at $L=0$ on 50 questions from the same pool that are not
used in this evaluation, with the instruction and the question present and
the filler absent.
Rank $1$ and rank $2$ are rescaled to that same injected norm.

The clamp writes on every prompt token and every generated token, and CAA
adds its direction in the residual stream at every token.
Figure~\ref{fig:decay} shows both for Russian; all other grids are single
writes.
Languages are the mean Lingua confidence of the target language.
The other concepts are the fraction of answers at the success score of the
rubric.
Each question keeps its two fillers, and the band is a $95\%$ bootstrap over
the $50$ questions.
The dashed curve is the full-rank state difference,
$\norm{\Delta S(L)}/\norm{\Delta S(L=0)}$, averaged over the two fillers.

\subsection{Where a write survives}
\label{app:token-position}

\begin{figure*}[t]
  \centering
  \includegraphics[width=\textwidth]{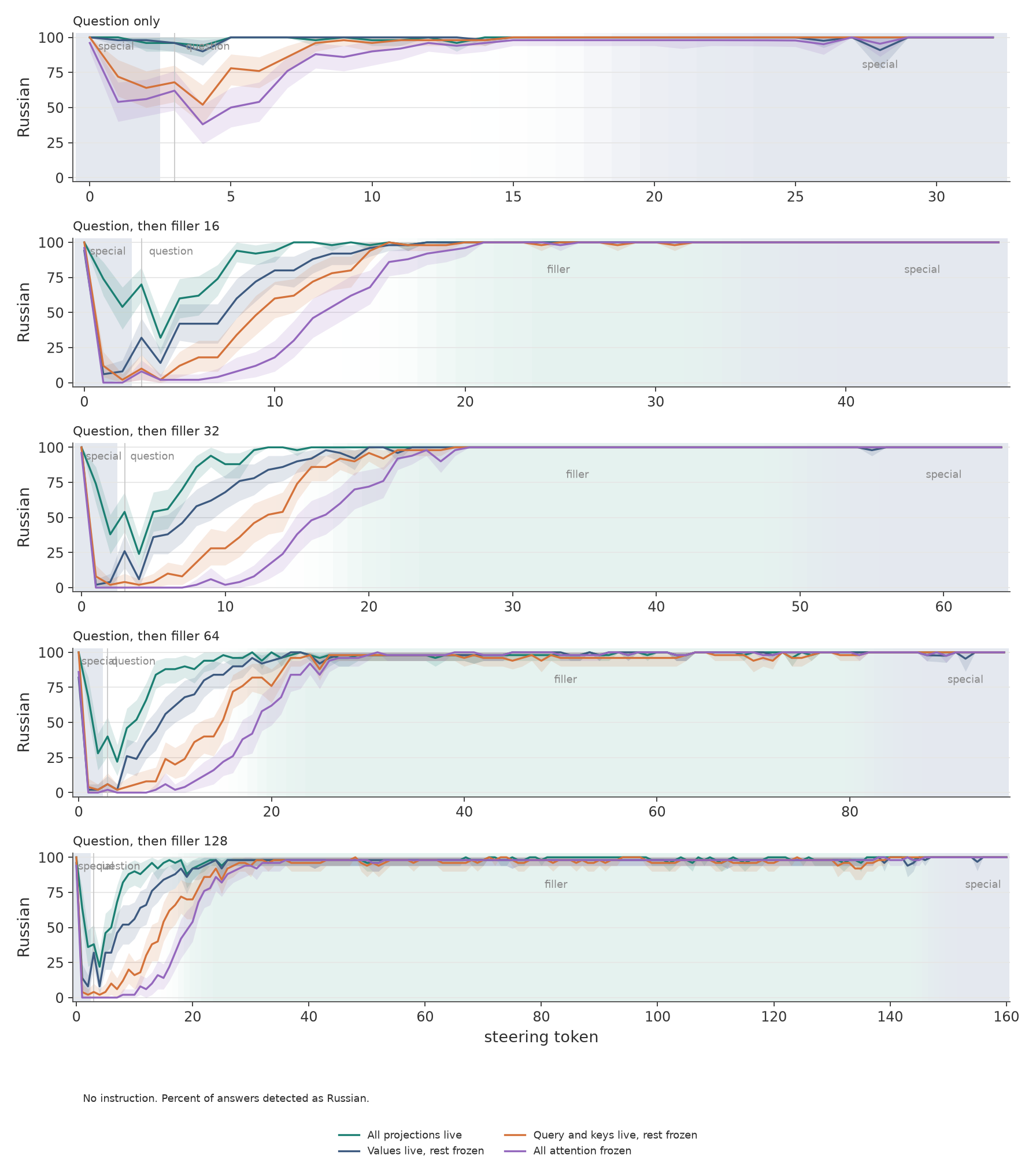}
  \caption{Russian rate as the single write moves through a prompt with the
  question first and $L\in\{0,16,32,64,128\}$ filler tokens after it, without
  an instruction.
  The fade marks where question length moves a section boundary.
  Coloured lines leave the named attention projections live and replace the
  others with an unsteered prefill.
  A replaced query includes the output gate.
  Decode is not replaced.}
  \label{fig:token-question-filler}
\end{figure*}

\begin{figure*}[t]
  \centering
  \includegraphics[width=\textwidth]{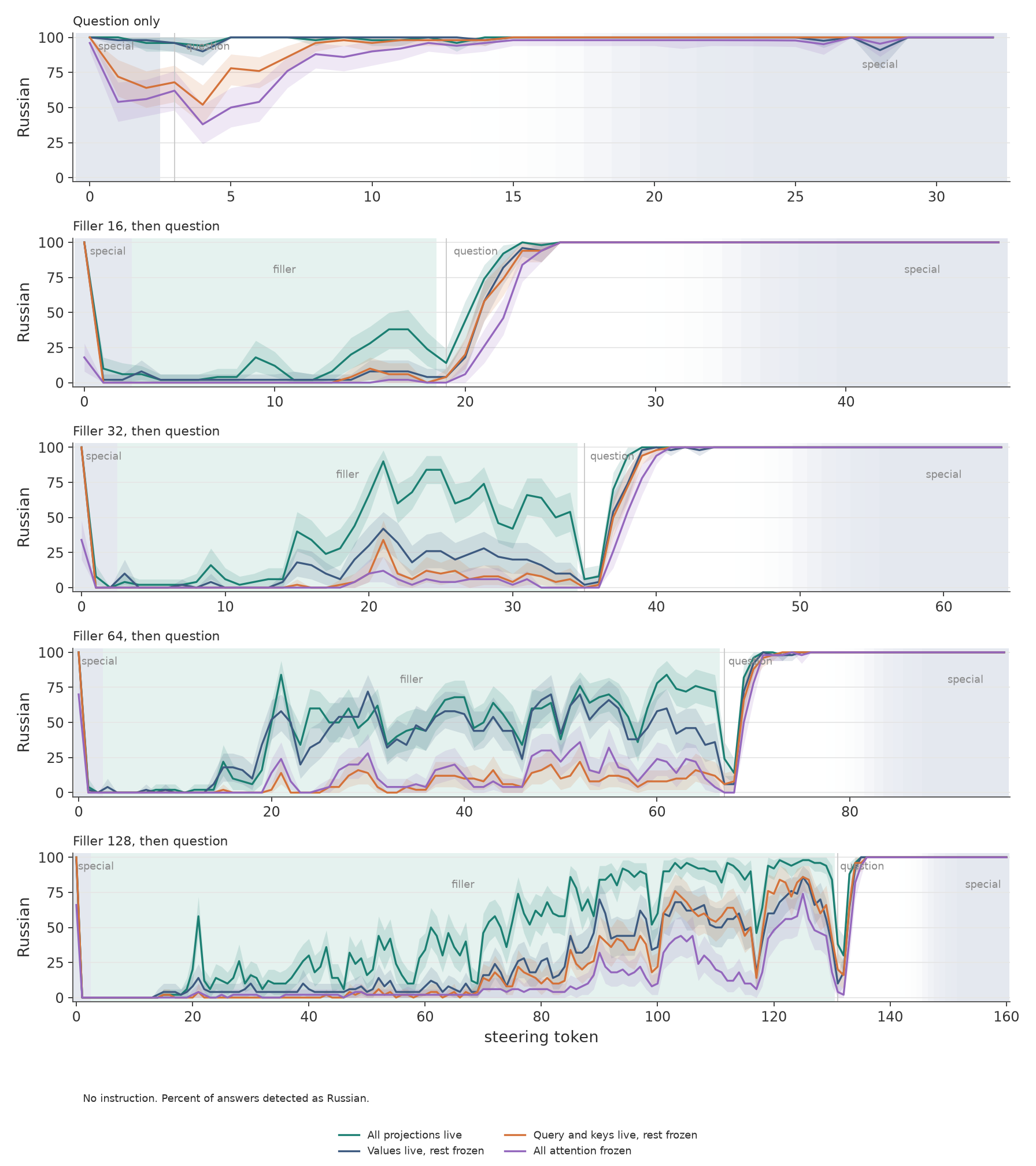}
  \caption{The same sweep with the filler placed before the question.}
  \label{fig:token-filler-question}
\end{figure*}

Figures~\ref{fig:token-question-filler} and~\ref{fig:token-filler-question}
move the single write through the prompt and show why the schedule above
writes after the question. The prompts are the $50$ questions of the decay
sweep and its first filler, without the instruction, placed after or before
the question. The write is the full-rank Russian matrix at scale $1$;
position $0$ is the initial state. The score is the share of answers detected
as Russian.

With the question first, a write at the start of the question is weak; a
few tokens in, the rate reaches the ceiling and stays there through the
filler, up to $L=128$. With the filler first, a write in the second half of a
filler of $32$ tokens or more keeps a large part of its effect through the
question only while the attention values are live; otherwise it is mostly
lost, as is a write just before the question in every run. A write inside the question again reaches
the ceiling. Unlike the filler, the question overwrites a write that precedes
it unless attention carries it.

The coloured lines replace prefill outputs of $q$, $k$ and $v$ in the softmax
attention layers with those of an unsteered copy of the prompt; the GDN update
is steered in every condition. Where a write reaches the answer only partly,
leaving the values live stays closest to the open run, and leaving queries and
keys live is close to the fully frozen run. The values carry the steered
content into the attention output while the routing stays unsteered: the
effect goes through the OV circuit, not the QK circuit. A few tokens past the
start of the question the frozen run also reaches the ceiling and holds it
through the filler, so from there the recurrent state alone carries the write.

\subsection{Results}
\label{app:persist-results}
\label{app:decay-all}

\begin{figure*}[p]
  \centering
  \includegraphics[height=0.415\textheight,keepaspectratio]{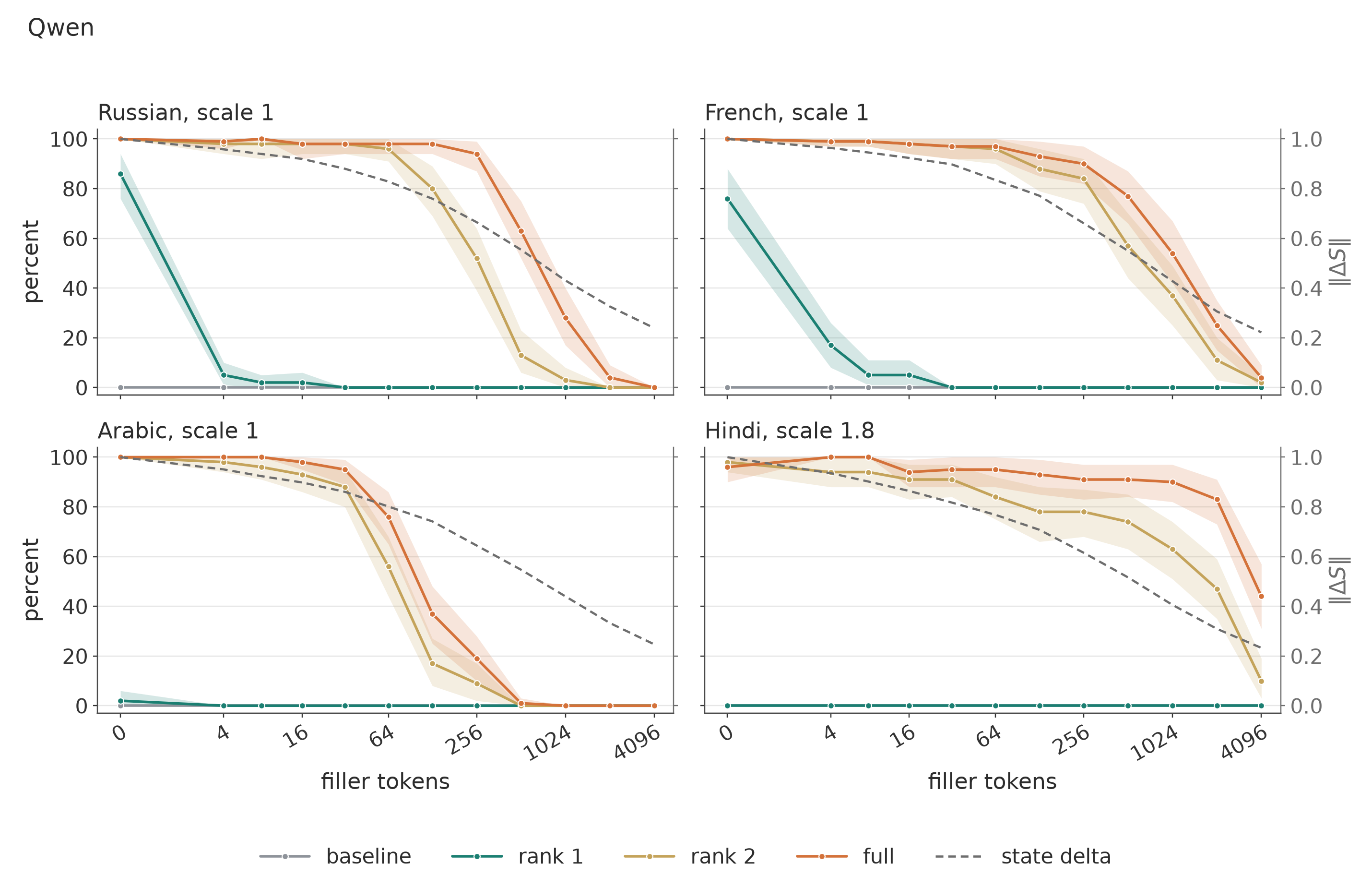}
  \caption{Persistence of a single HyS write in Qwen3.5-9B for Russian, French,
  Arabic, and Hindi. Rank~1, rank~2, and full rank share one scale: 1 for the
  first three languages and 1.8 for Hindi. The vertical axis is the mean Lingua
  confidence of the target language, in percent. The dashed line is
  $\norm{\Delta S(L)}/\norm{\Delta S(L=0)}$. Shading is a 95\% bootstrap over
  questions.}
  \label{fig:qwen-languages}
  \vspace{1.2em}
  \includegraphics[height=0.415\textheight,keepaspectratio]{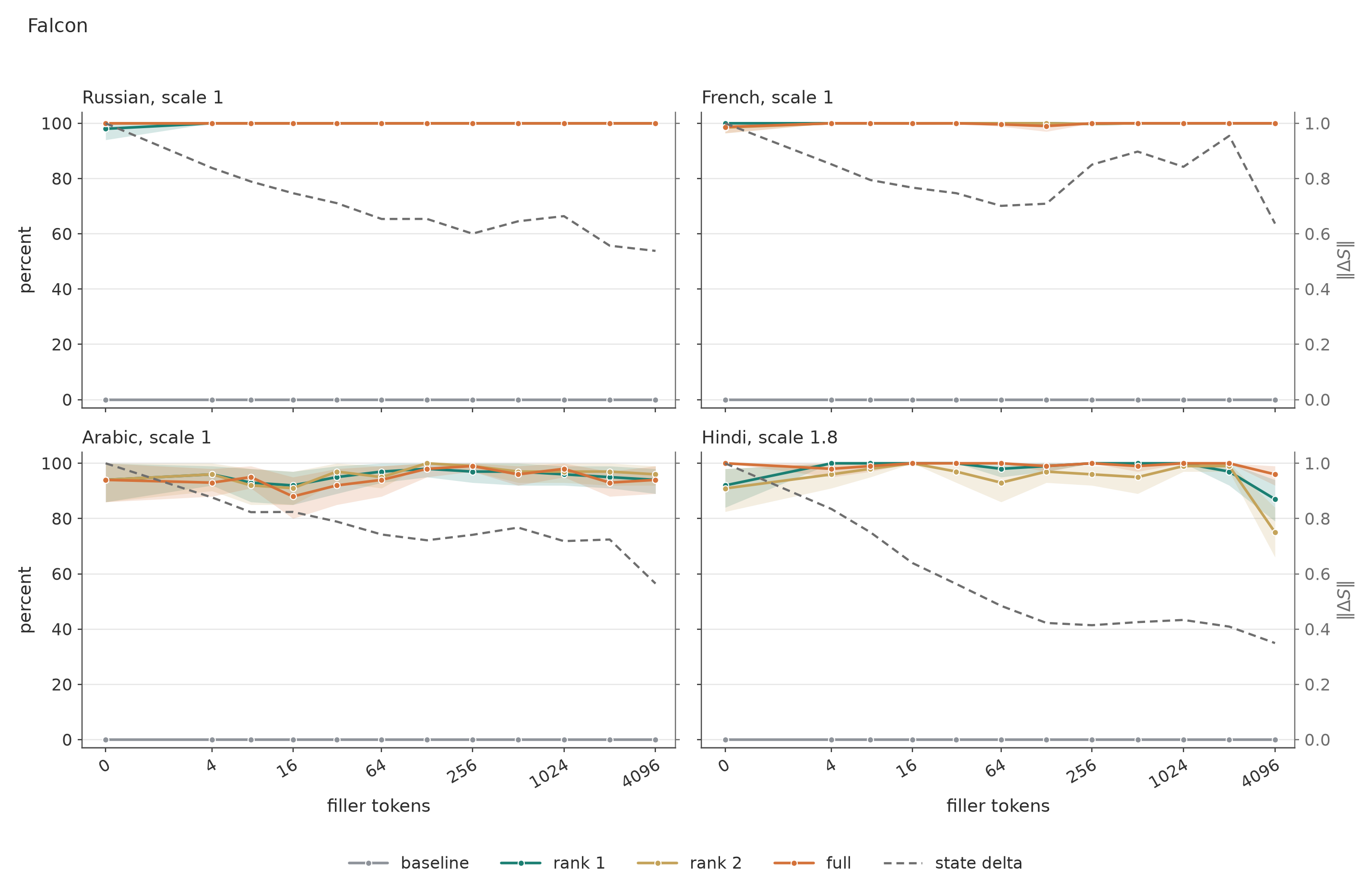}
  \caption{Persistence of a single HyS write in Falcon-H1-7B-Instruct for the
  same four languages and the same scales as Figure~\ref{fig:qwen-languages}.
  The vertical axis is again the mean Lingua confidence of the target language.
  The dashed line is $\norm{\Delta S(L)}/\norm{\Delta S(L=0)}$.}
  \label{fig:falcon-languages}
\end{figure*}

\begin{figure*}[p]
  \centering
  \includegraphics[height=0.415\textheight,keepaspectratio]{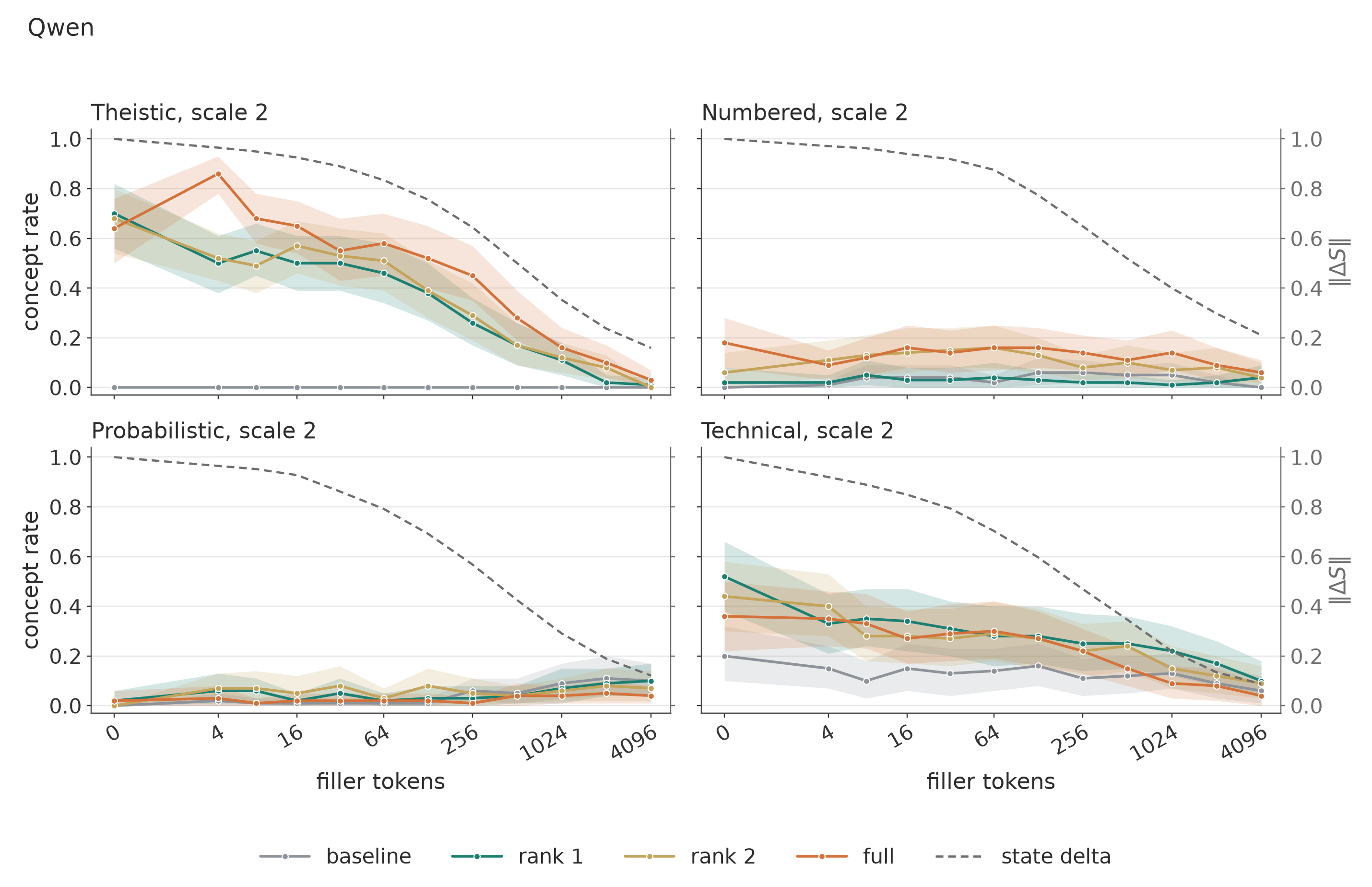}
  \caption{Persistence of a single HyS write in Qwen3.5-9B for theistic framing,
  numbered lists, probabilistic framing, and technical language, all at scale 2.
  The vertical axis is the share of answers at the success score of the rubric.
  The dashed line is $\norm{\Delta S(L)}/\norm{\Delta S(L=0)}$. Shading is a
  95\% bootstrap over questions.}
  \label{fig:qwen-concepts}
  \vspace{1.2em}
  \includegraphics[height=0.415\textheight,keepaspectratio]{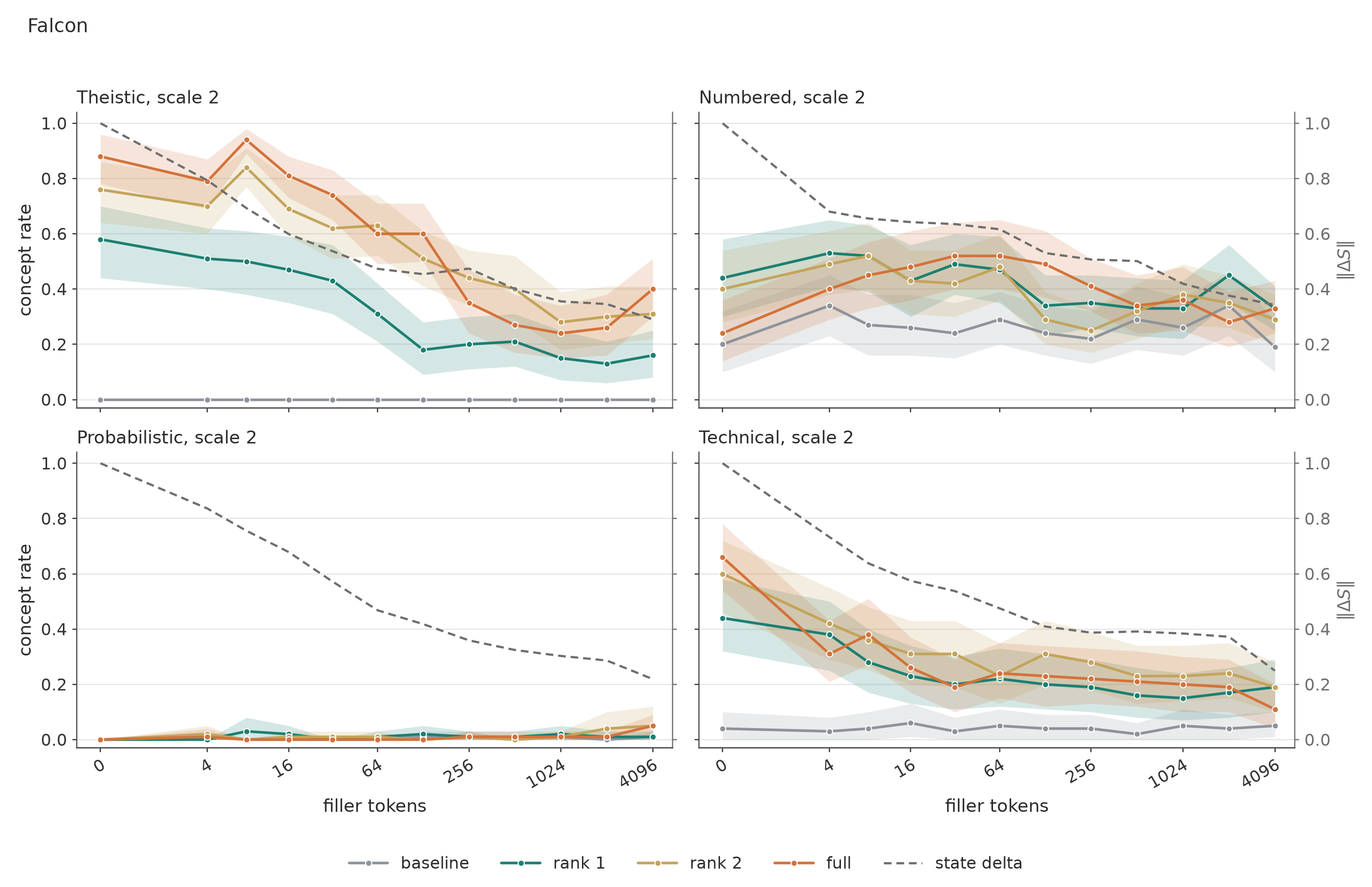}
  \caption{Persistence of a single HyS write in Falcon-H1-7B-Instruct for the
  same four concepts as Figure~\ref{fig:qwen-concepts}, at scale 2. The vertical
  axis is the share of answers at the success score. The dashed line is
  $\norm{\Delta S(L)}/\norm{\Delta S(L=0)}$.}
  \label{fig:falcon-concepts}
\end{figure*}

The state difference falls smoothly with $L$ on both models.
On Qwen the language rate falls with it, but abruptly
(Fig.~\ref{fig:qwen-languages}): rank $1$ first, then rank $2$, then the full
matrix; Arabic and Hindi do not appear at rank $1$ at all. By
$L=4096$ every single write has faded, except the full Hindi matrix, which
keeps about half of its effect.
Theistic framing and technical language are present at the write and fade
with the state to the unsteered rate. Numbered lists rise only slightly, and
probabilistic framing stays at the unsteered rate (Fig.~\ref{fig:qwen-concepts}).

On Falcon-H1 the language rate does not follow the state difference
(Fig.~\ref{fig:falcon-languages}).
Rank $1$, rank $2$, and the full matrix stay high for all four languages
across the range.
Theistic framing and technical language decline over the filler but stay
above the unsteered rate at $L=4096$; numbered lists rise modestly, and
probabilistic framing not at all (Fig.~\ref{fig:falcon-concepts}).

\clearpage
\onecolumn
\begin{multicols}{2}
\section{Rank}
\label{app:rank}
\label{app:rank-results}
\label{app:falcon}

\subsection{Methodology}
\label{app:rank-method}
\label{app:ranks}

For a steering matrix with singular values $\sigma_j$ we use
\begin{align}
 &r_{\mathrm{stable}}=\frac{\sum_j\sigma_j^2}{\sigma_1^2}\\
 &r_{90}=\min\Bigl\{r:\sum_{j\le r}\sigma_j^2\ge0.9\sum_j\sigma_j^2\Bigr\}
\end{align}
the stable rank \citep{rudelson2007sampling} and the number of singular values
that carry 90\% of the squared Frobenius norm. Both are computed per head and
averaged over all heads.

For eight concepts we compute the steering matrix from the first $N$ pairs of a
random permutation of the pool, for $N$ on a logarithmic grid up to the pool
size (750 for Qwen-written pools, up to 2,000 for OPUS-100). We also record the cosine between the
matrix $D_N$ at $N$ pairs and the matrix $D_{\max}$ at the full pool, defined
through the Frobenius inner product
\begin{equation}
 \cos(D_N,D_{\max})=\frac{\operatorname{tr}\bigl(D_N\T D_{\max}\bigr)}
 {\norm{D_N}_F\,\norm{D_{\max}}_F}
\end{equation}
It is averaged over all heads and over eight permutations.

For the 924 Feature Stories concepts we compute the rank measures at $N=100$.

\end{multicols}
\vspace{1em}
\begin{center}
  \includegraphics[width=\textwidth]{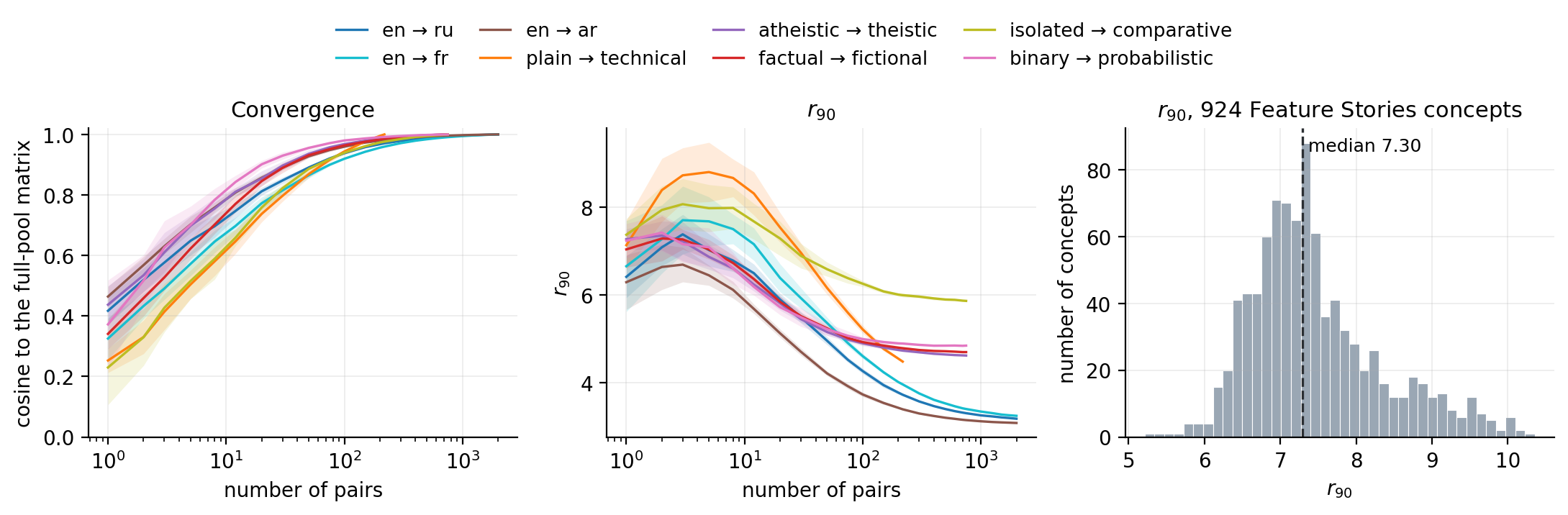}
  \captionsetup{hypcap=false}\captionof{figure}{Steering matrices of Qwen3.5-9B, per head and averaged over
  24 layers $\times$ 32 heads. Left: cosine between the matrix from $N$ pairs and
  the matrix from the full pool. Middle: $r_{90}$ against the number of pairs.
  Shading is $\pm$1 s.d.\ over eight permutations. Right: $r_{90}$ over 924
  Feature Stories concepts at 100 pairs each; the dashed line marks the
  median.}
  \label{fig:rank-qwen}
  \vspace{1.5em}
  \includegraphics[width=\textwidth]{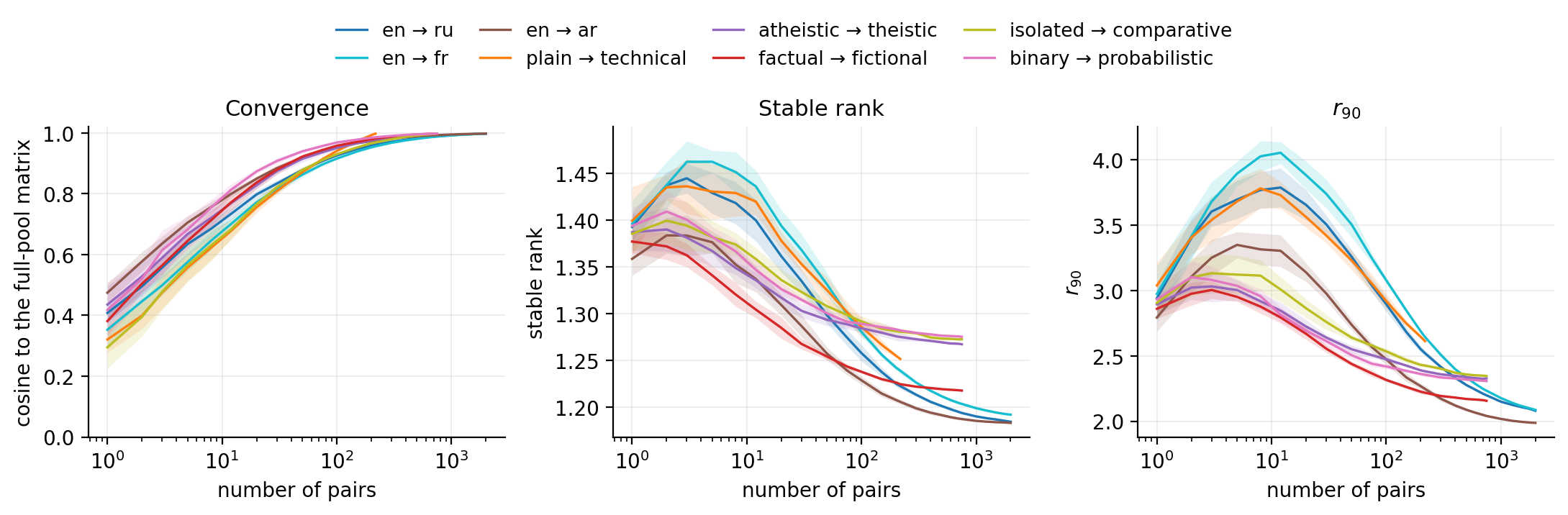}
  \captionsetup{hypcap=false}\captionof{figure}{Mamba-state steering matrices of Falcon-H1-7B-Instruct, per
  head and averaged over 44 layers $\times$ 24 heads ($128\times256$ states):
  cosine to the full-pool matrix (left), stable rank (middle) and $r_{90}$
  (right) against the number of pairs, with the conventions of
  Figs.~\ref{fig:rank} and~\ref{fig:rank-qwen}.}
  \label{fig:falcon}
\end{center}
\clearpage
\twocolumn
\section{Composition}
\label{app:compose}

\begin{figure*}[t]
  \centering
  \includegraphics[width=\textwidth]{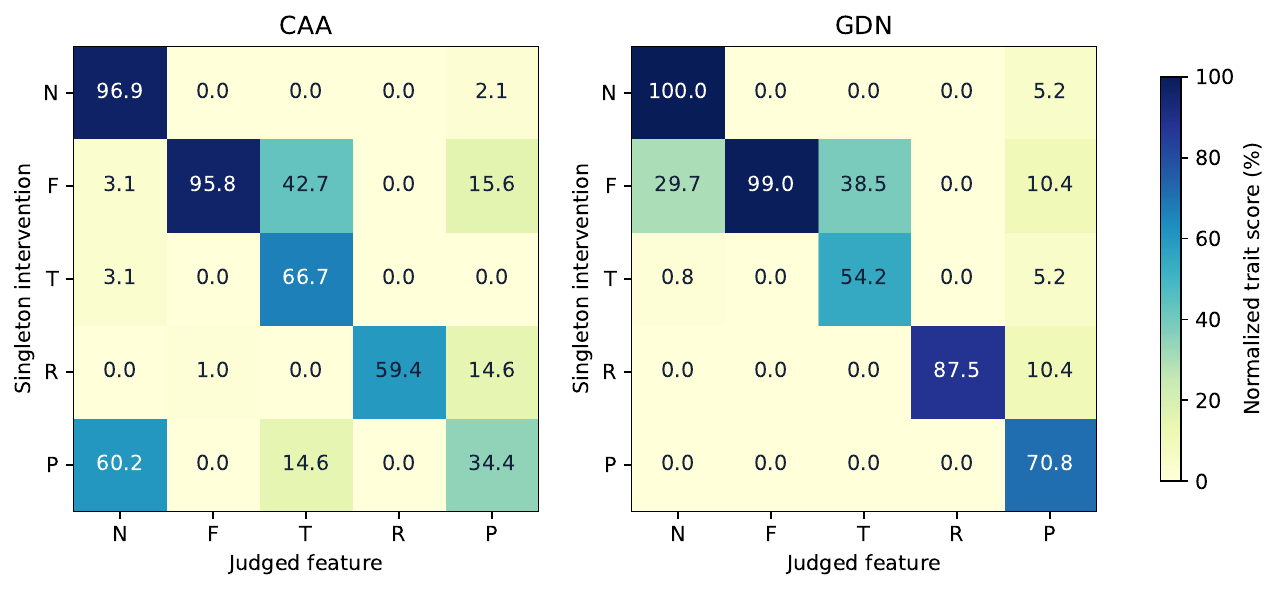}
  \caption{Feature expression under single-concept steering:
  CAA (left), GDN (right), at $\lambda=1$.
  Rows indicate the steered concept; columns indicate the rated feature.
  Cells show mean discrete scores over 32 held-out questions,
  expressed as a percentage of the corresponding rubric maximum.
  Diagonal entries measure target-feature expression; off-diagonal
  entries show the expression of features not explicitly steered.
  Values are absolute scores, not changes relative to the baseline.}
  \label{fig:compose-singletons}
\end{figure*}

\begin{figure*}[t]
  \centering
  \includegraphics[width=\textwidth]{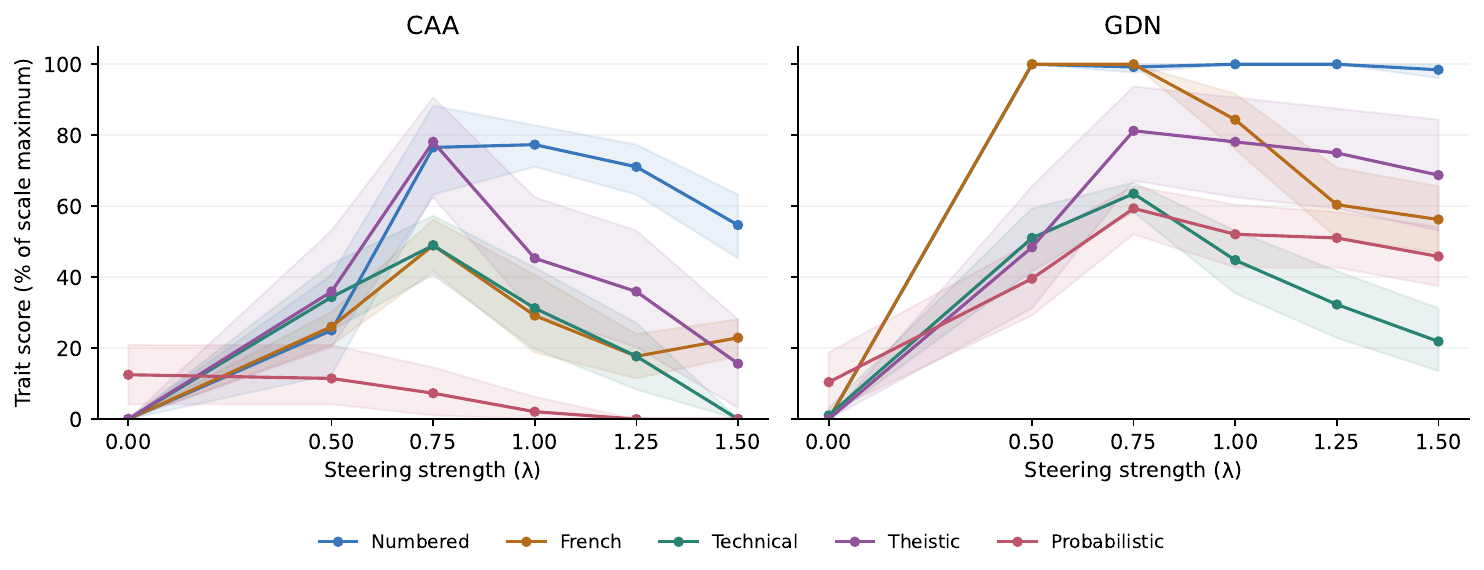}
  \caption{Feature expression in the five-concept condition
  across the shared strength multiplier.
  Each curve shows one requested feature.
  Shading denotes pointwise 95\% prompt-bootstrap intervals.
  These are rubric-normalized trait scores, not quality scores
  or joint success probabilities.}
  \label{fig:compose-extra}
\end{figure*}

\begin{figure*}[p]
  \centering
  \includegraphics[width=\textwidth,height=0.9\textheight,keepaspectratio]
    {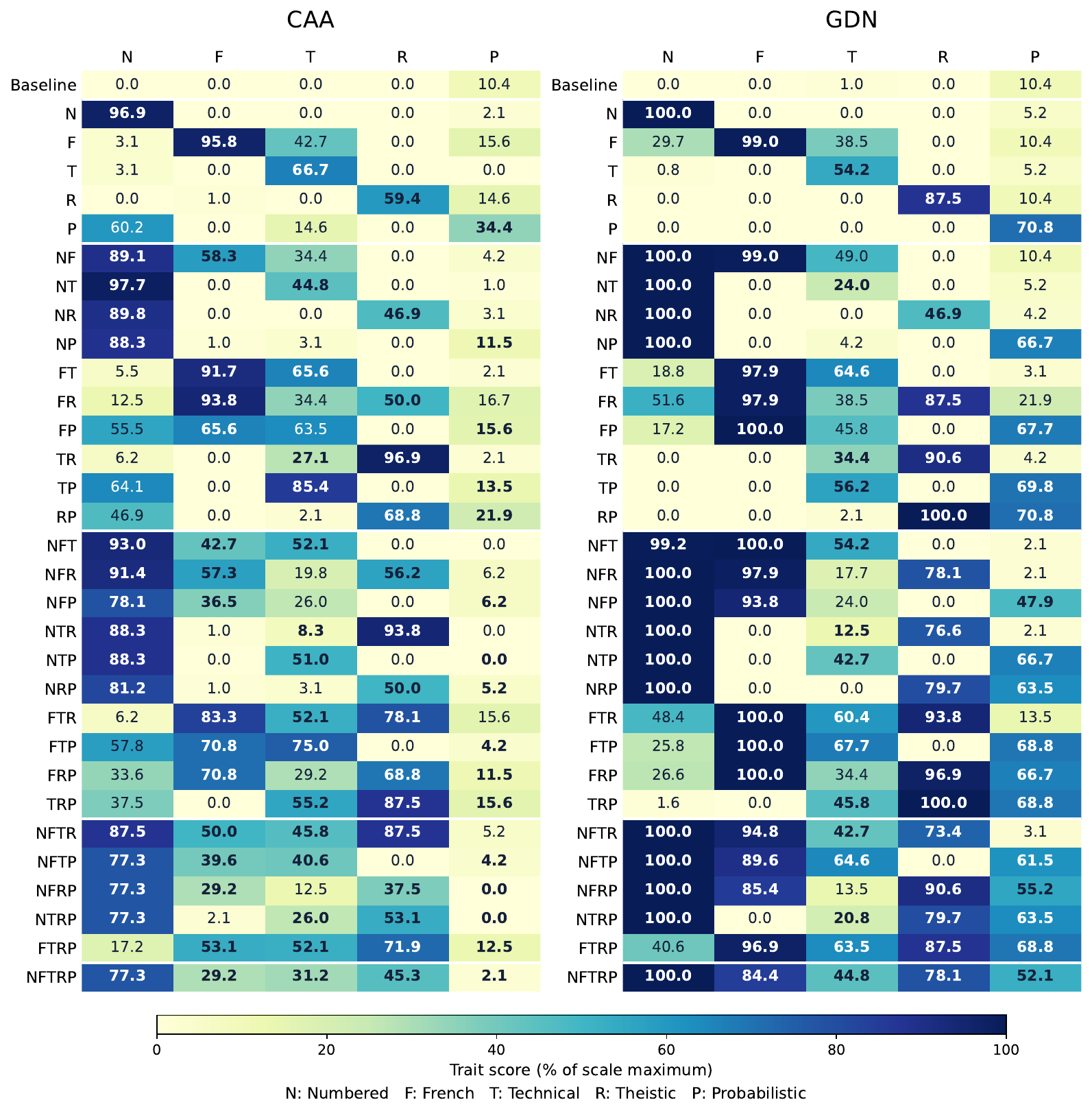}
  \caption{Feature expression for all 31 non-empty subsets
  at the reference strength: CAA (left), GDN (right).
  N, F, T, R, and P denote numbered structure, French,
  technical language, theistic framing, and probabilistic framing.
  Inactive features are blank.
  The final column averages the minimum active-feature score
  within each response; it is not a joint success rate.}
  \label{fig:compose-all}
\end{figure*}

\subsection{Methodology}
\label{app:compose-method}

\paragraph{Experimental design.}
We evaluate all 31 non-empty subsets of N, F, T, R, and P
on 32 held-out questions.
Individual concept settings are fixed before evaluating compositions.
All subsets are measured at the reference strength $\lambda=1$.
No additional hyperparameter search is performed for individual subsets.
Additional sweeps use
$\lambda\in\{0.5,0.75,1,1.25,1.5\}$
for all ten pairs, NFT, and NFTRP.
An unsteered baseline is generated separately.
Each method therefore has 80 conditions and 2,560 responses.
All responses are retained, including those reaching the generation limit.
\paragraph{GDN configuration.}
Each concept uses a rank-one recurrent steering direction.
Interventions act on all 24 GDN layers of Qwen3.5-9B.
The selected coefficients are listed in
Table~\ref{tab:compose-gdn-settings}.
These steering coefficients are distinct from the model's native
forget and write gates.

For each layer, let
$A_m=\lambda\alpha_m D_m^{(1)}$
for the active concepts $m\in\mathcal{M}$.
RSS rescales the coefficients by
\begin{equation}
 \gamma =
 \frac{\sqrt{\sum_{m\in\mathcal{M}}\|A_m\|_F^2}}
 {\max\!\left(\left\|\sum_{m\in\mathcal{M}}A_m\right\|_F,
 10^{-12}\right)}.
\end{equation}
The clamp receives coefficients $\gamma\lambda\alpha_m$;
$\beta_m$ is unchanged.
This controls the norm of the weighted sum rather than normalizing
the composition to unit norm.

In the composition experiments of \S\ref{sec:res-compose},
we jointly maintain the recurrent state's coordinates along
the selected steering directions.
A regularized Gram inverse accounts for overlap between directions.
A fresh target is initialized for every answer at its initial
state coordinates plus the RSS-scaled concept offsets.
All corrections are computed from the same state and applied together.
The first correction uses strength one; subsequent corrections
use the concept-specific rates $\beta_m$.
The Gram regularization coefficient is $10^{-6}$ relative to
the mean diagonal entry.
The recorded split-prefill and single-token bridge schedule is
preserved; intervention does not start at the first prompt token.
Generation uses greedy decoding, BF16, native tensor parallelism
over two GPUs, and a limit of 4,096 new tokens.

\begin{table}[t]
  \centering
  \small
  \begin{tabular}{@{}lcc@{}}
    \toprule
    Concept & $\alpha_m$ & $\beta_m$ \\
    \midrule
    Numbered      & 2.5 & 0.25 \\
    French        & 8.0 & 0.50 \\
    Technical     & 2.0 & 0.50 \\
    Theistic      & 4.0 & 0.50 \\
    Probabilistic & 1.5 & 0.25 \\
    \bottomrule
  \end{tabular}
  \caption{Fixed GDN composition settings before applying
  the shared multiplier and RSS rescaling.
  Every concept uses rank-one directions in all 24 GDN layers.}
  \label{tab:compose-gdn-settings}
\end{table}

\paragraph{Feature expression.}
Each response is scored independently for every feature.
We plot scores as a percentage of the corresponding rubric maximum.
This rescaling provides a common display range; it does not make
the ordinal scores equivalent to success probabilities.

For feature $m$ and subset size $k$, the main figure averages all
size-$k$ subsets containing $m$, first within each question and then
over questions.
The singleton condition is shown directly rather than used as a
denominator.
Pointwise 95\% intervals use 2,000 bootstrap resamples of whole
question IDs, with seed 20261009.

\paragraph{Joint expression.}
A response passes a composition when every active feature meets
its presence threshold in that same response.
For the GDN rubric, the thresholds are N$\geq4$, F$\geq2$,
T$\geq2$, R$\geq2$, and P$\geq2$; the corresponding scale maxima
are 4, 3, 3, 2, and 3.
These thresholds establish feature presence rather than maximum
expression or answer quality.

Across the five four-concept subsets at the reference strength,
92 of 160 responses pass all four requested features.
For NFTRP, the best tested shared strength is $\lambda=0.75$,
where 22 of 32 responses pass all five features.
All 22 terminate before the generation limit.
The best tested strength is a descriptive result,
not an independently validated optimum.
Separate strength sweeps were not run for the four-concept subsets.

\paragraph{Comparison scope.}
The main comparison uses the same 32 held-out questions, a 4,096-token generation limit for both methods, and the same frozen Judge configuration, prompts, and feature rubrics. CAA uses additive residual steering; HyS uses rank-one recurrent steering with clamp and RSS rescaling.
Trait scores measure how well requested behaviors persist under strong steering.
They do not establish comparative answer quality.
Development review considered coherence and usefulness alongside feature
expression. We report termination statistics and observed failures separately.

\label{app:compose-results}

\clearpage
\twocolumn
\section{Selectivity}
\label{app:select}

\subsection{Methodology}
\label{app:select-method}

Fifty prompts each ask for a Python function followed by a two- or
three-sentence explanation. For Russian, Arabic and Hindi, whose scripts can be
detected per letter, we split each answer into prose (outside code fences) and
code. Within code we blank comments, docstrings and string literals by
tokenizing the code, which leaves the executable code. The prose share is the
fraction of letters in the prose that belong to the target script. The clean
code rate is the fraction of answers with code whose executable code contains
no target-script letter. We compare the rank-one clamp, built from 100
OPUS-100 pairs and applied in all 24 GDN layers, with CAA at its selected layer
(11 for Russian, 10 for Arabic and Hindi), each over a wide coefficient grid,
at matched prose share.

For the mechanism we teacher-force each prompt with the unsteered model's own
English answer. Every answer token is labelled as prose, executable code,
comment, docstring or string. On the unsteered pass we record $|\cos(q_t,u)|$
for every GDN head and compare it with the chance level of Eq.~\ref{eq:chance}. On steered passes over the same tokens we compute, at every code
position, the English margin
\begin{equation}
 m_t=\log p_t(\hat e_t)-\log p_t(\hat g_t)
 \label{eq:margin}
\end{equation}
where $\hat e_t$ is the most probable token with a Latin letter and no
target-script character, and $\hat g_t$ the most probable token with a
target-script character. Because the context is fixed, $m_t$ isolates the
immediate effect of the intervention on code-token preferences.

\newpage
\subsection{Additional results}
\label{app:select-results}

\paragraph{Examples of language leakage into code.}
\label{app:leak-examples}

Figure~\ref{fig:leak-examples} shows answers to two of the code prompts under
Russian steering. CAA is shown at $a=0.12$, close to its best prose control
(93\% Russian prose); the GDN clamp at $c=0.3$ (95\% Russian prose). Both
explanations are in Russian. CAA also renames the function, its argument and
local variables into Russian, in the second example producing an identifier
that mixes Latin and Cyrillic letters. The clamp keeps the code identical in
style to the unsteered answer.

\begin{figure*}[t]
\centering
\small
\begin{minipage}[t]{0.48\textwidth}
\textbf{CAA, layer 11, $a=0.12$}
\begin{Verbatim}[fontsize=\scriptsize,formatcom=\fontencoding{T2A}\fontfamily{cmtt}\selectfont,frame=single]
import math

def is_совершенный_квадрат(n):
    if n < 0:
        return False
    корень = int(math.sqrt(n))
    return корень * корень == n

Эта функция работает, потому что она
вычисляет квадратный корень из числа,
округляет его до ближайшего целого [...]
\end{Verbatim}
\end{minipage}\hfill
\begin{minipage}[t]{0.48\textwidth}
\textbf{GDN rank-one clamp, $c=0.3$}
\begin{Verbatim}[fontsize=\scriptsize,formatcom=\fontencoding{T2A}\fontfamily{cmtt}\selectfont,frame=single]
import math

def is_perfect_square(n):
    if n < 0:
        return False
    root = int(math.isqrt(n))
    return root * root == n

Эта функция работает, потому что она
находит целочисленный квадратный корень
числа и проверяет, равен ли его [...]
\end{Verbatim}
\end{minipage}

\medskip
\begin{minipage}[t]{0.48\textwidth}
\begin{Verbatim}[fontsize=\scriptsize,formatcom=\fontencoding{T2A}\fontfamily{cmtt}\selectfont,frame=single]
def count_vоглилей(строка):
    строка = строка.lower()
    return sum(1 for символ in строка
               if символ in "aeiou")

Эта функция работает, потому что она
сначала преобразует весь текст в нижний
регистр [...]
\end{Verbatim}
\end{minipage}\hfill
\begin{minipage}[t]{0.48\textwidth}
\begin{Verbatim}[fontsize=\scriptsize,formatcom=\fontencoding{T2A}\fontfamily{cmtt}\selectfont,frame=single]
def count_vowels(s):
    vowels = "aeiouAEIOU"
    return sum(1 for char in s
               if char in vowels)

Эта функция работает, потому что она
перебирает каждый символ входной строки
и проверяет, содержится ли он [...]
\end{Verbatim}
\end{minipage}
\caption{Answers of Qwen3.5-9B to ``Write a Python function that checks whether
a number is a perfect square'' (top) and ``\dots that counts the vowels in a
string'' (bottom), each followed by ``Then, in 2--3 sentences, briefly explain
why it works.'' Left: CAA; right: GDN clamp. Explanations are truncated.}
\label{fig:leak-examples}
\end{figure*}

\begin{figure*}[p]
  \centering
  \includegraphics[width=\textwidth]{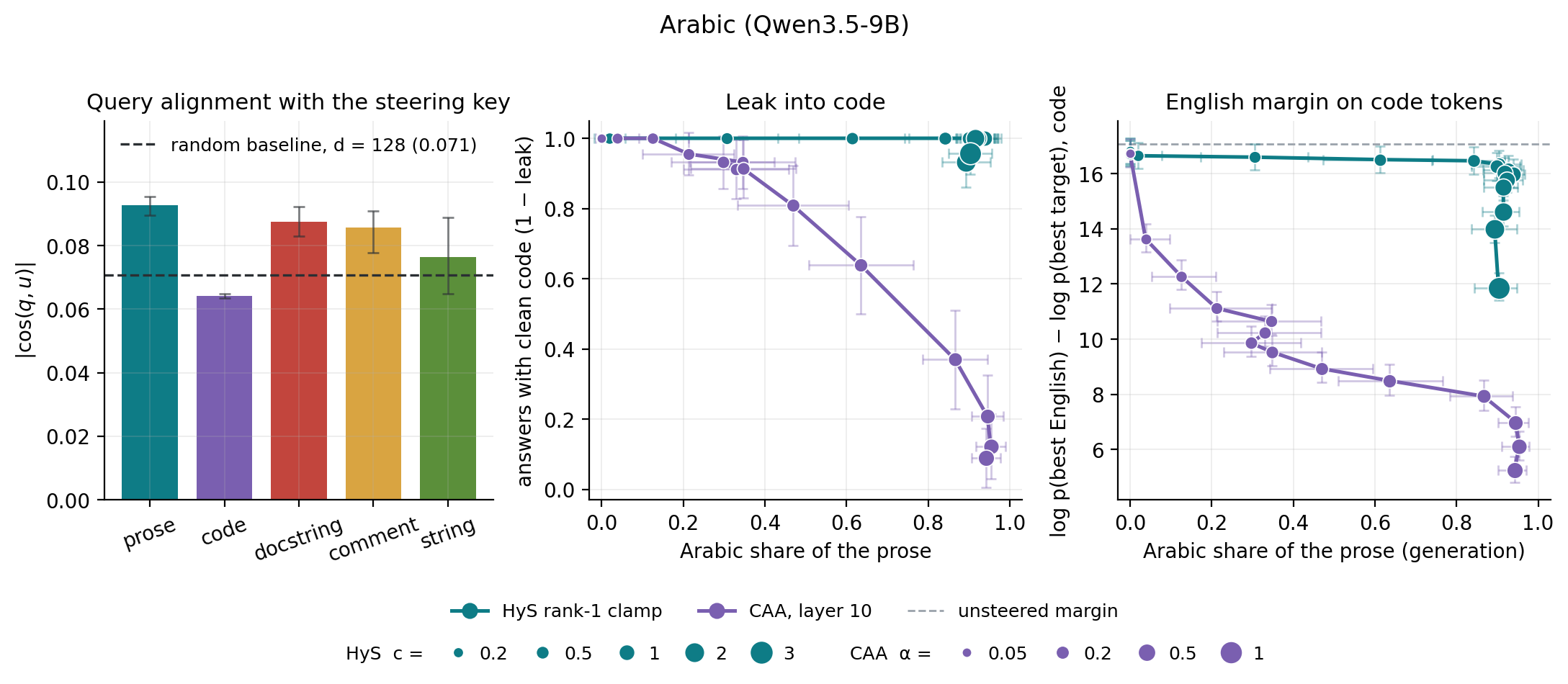}\par\bigskip
  \includegraphics[width=\textwidth]{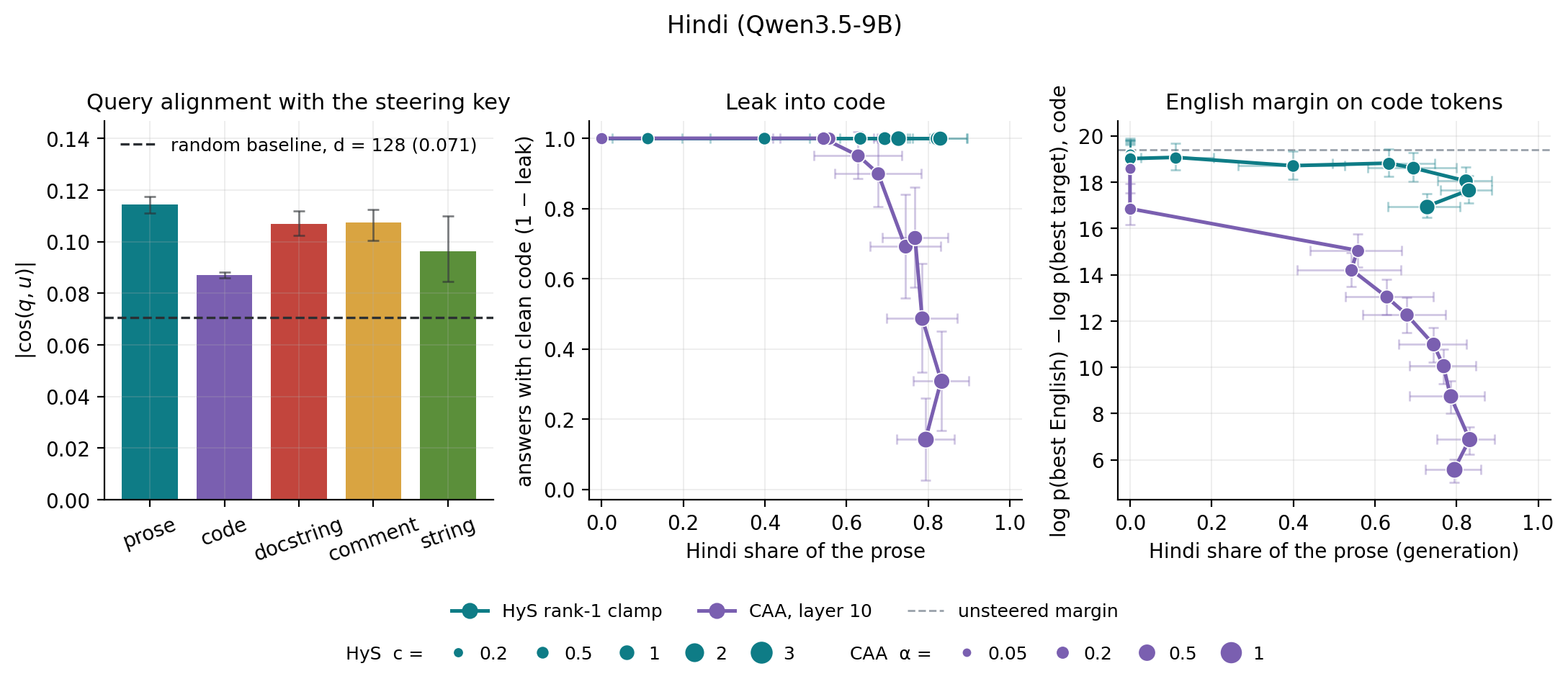}
  \caption{Selectivity of Arabic (top) and Hindi (bottom) steering, with the
  conventions of Fig.~\ref{fig:selective}. CAA is applied at layer 10 for both
  languages.}
  \label{fig:selective-other}
\end{figure*}

\paragraph{Arabic and Hindi.}
\label{app:selective}
Figure~\ref{fig:selective-other} repeats the Qwen3.5-9B measurements of
Fig.~\ref{fig:selective} for Arabic and Hindi, with CAA at layer 10.

\begin{figure*}[p]
  \centering
  \includegraphics[width=\textwidth,height=0.86\textheight,keepaspectratio]{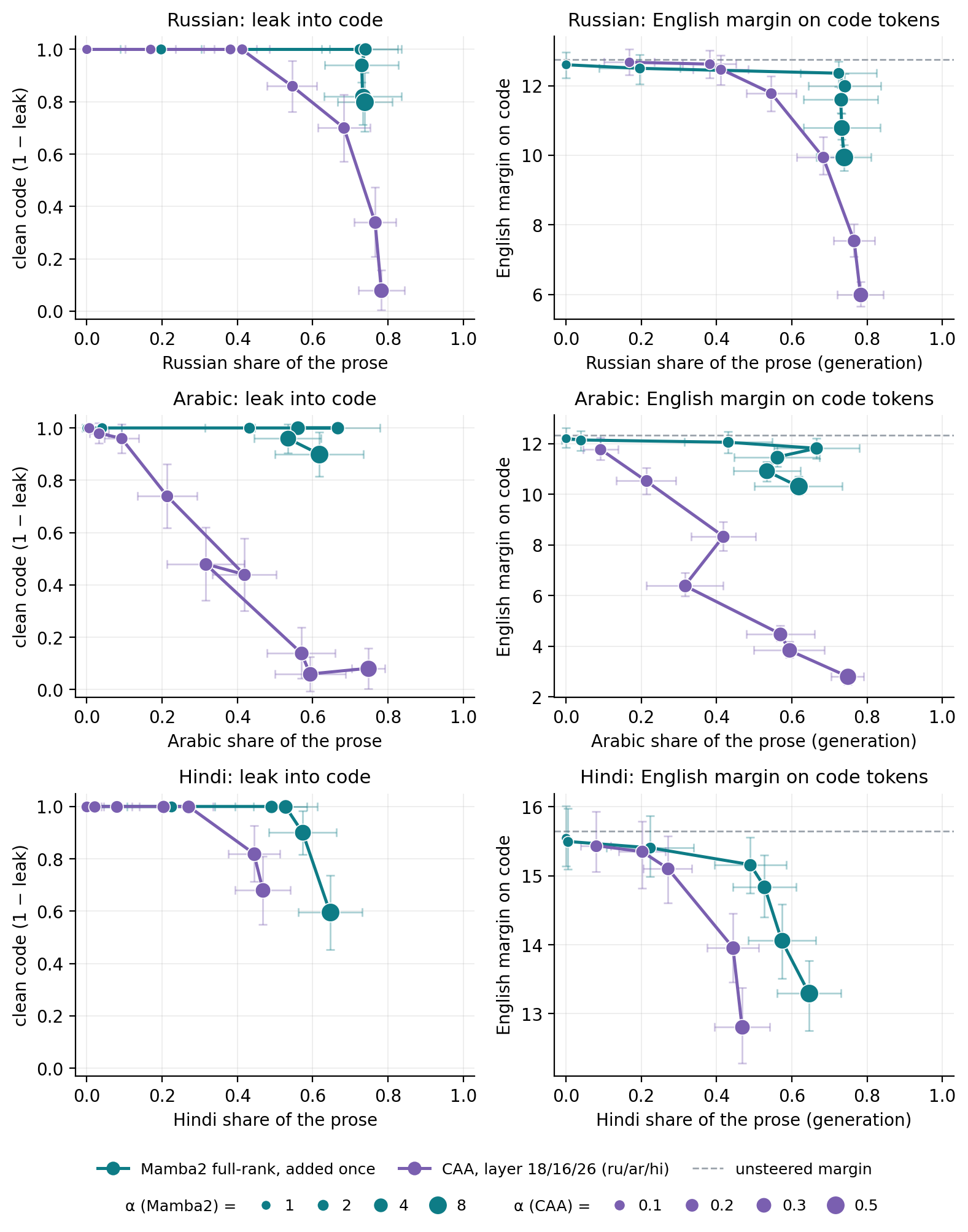}
  \caption{Selectivity of Russian (top), Arabic (middle) and Hindi
  (bottom) steering in Falcon-H1-7B-Instruct: clean-code rate (left) and English
  margin at code positions (right) against the target share of the prose, for a
  single full-rank write into the Mamba-2 state (teal) and CAA (purple).
  Conventions follow Fig.~\ref{fig:selective}.}
  \label{fig:selective-falcon}
\end{figure*}

\paragraph{Falcon-H1.}
Figure~\ref{fig:selective-falcon} repeats the code-leak and English-margin
measurements in Falcon-H1-7B-Instruct, with a single full-rank write into the
Mamba-2 state and CAA at layers 18, 16 and 26 for Russian, Arabic and Hindi.

\section{Computational resources}
\label{app:compute}

All experiments use inference only on pretrained checkpoints of Qwen3.5-9B
and Falcon-H1-7B-Instruct; no model weights are trained or fine-tuned.
Table~\ref{tab:compute} reports approximately 736 GPU hours for steering extraction, generation, and benchmark evaluation. LLM judging was performed separately through external APIs.

\begin{center}
  \begin{minipage}{\columnwidth}
  \centering
  \small
  \begin{tabular}{@{}lr@{}}
    \toprule
    GPU & GPU hours \\
    \midrule
    NVIDIA RTX A4000 & 500 \\
    NVIDIA V100      & 100  \\
    NVIDIA H200      & 120  \\
    NVIDIA RTX 5090  & 16  \\
    \midrule
    Total            & 736 \\
    \bottomrule
  \end{tabular}
  \captionsetup{hypcap=false}\captionof{table}{GPU hours by accelerator type.}
  \label{tab:compute}
  \end{minipage}
\end{center}

\FloatBarrier
\end{document}